%% file: arxiv.tex
\PassOptionsToPackage{table,xcdraw}{xcolor}
\PassOptionsToPackage{hyphens}{url}
\documentclass[titlefont=academicround,logoposition=abstract]{team_template}

\input{styles/arxiv}
\input{metadata}
\hypersetup{pdftitle={\PaperTitle},pdfauthor={\PaperAuthors{\PaperAuthorName}{, }{, }{\PaperAuthorName}{\PaperAuthorName}}}
\title{\PaperTitle}
\PaperAuthors{\ArxivAuthor}{}{}{\ArxivCorrespondingAuthor}{\ArxivCorrespondingAuthor}
\renewcommand{\affiliationlist}{\PaperAffiliations{\ArxivAffiliation}{, }{\\}}
\contribution[*]{\PaperCorrespondingAuthorNote}
\abstract{\input{sections/abstract}}
\metadata[Project Page]{\PaperProjectPage}

\begin{document}
\maketitle

\input{sections/body}

\FloatBarrier
\bibliographystyle{unsrt}
\bibliography{main}

\clearpage
\appendix
\section*{Appendix}
\input{sections/appendix}

\end{document}

%% file: styles/arxiv.tex
\usepackage{wrapfig}
\usepackage{amsmath}
\usepackage{algorithm}
\usepackage{algorithmic}
\usepackage{tabularx}
\usepackage{wasysym}

\input{styles/common}

\renewcommand{\PaperForICLR}[1]{}
\renewcommand{\PaperForArxiv}[1]{#1}
\renewcommand{\PaperFloatBarrier}{\FloatBarrier}
\renewcommand{\BeginPaperFigure}[1]{\begin{figure*}[!tp]}
\renewcommand{\BeginPaperTable}[1]{\begin{table*}[!tp]}
\renewcommand{\BeginPaperSingleTable}[1]{\begin{table}[!tp]}
\renewcommand{\BeginPaperSingleFigure}[1]{\begin{figure}[!tp]}
\renewcommand{\BeginPaperWrapTable}[2]{\begin{wraptable}{r}{#2}}
\renewcommand{\PaperQualityCaption}[1]{\caption{#1}}
\newcommand{\BeginArxivQualityWrapFigure}{\begin{wrapfigure}{r}{0.47\textwidth}}

\renewcommand{\PaperTableFont}{\fontsize{10}{12}\selectfont}
\renewcommand{\PaperWideTableSpacing}{2pt}
\renewcommand{\PaperAppendixTableFont}{\fontsize{10}{12}\selectfont}
\renewcommand{\PaperInterfaceHeight}{0.52\textheight}
\renewcommand{\PaperNavigationExampleWidth}{0.78\textwidth}

\newcommand{\ArxivAuthor}[2]{\author[#1]{#2}}
\newcommand{\ArxivCorrespondingAuthor}[2]{\author[#1,*]{#2}}
\newcommand{\ArxivAffiliation}[2]{\affiliationformat[#1]{#2}}

\renewcommand{\BeginPaperCoordinationTable}{\begin{table}[!tp]\centering}
\renewcommand{\EndPaperCoordinationTable}{\end{table}}
\renewcommand{\PaperCoordinationTableWidth}{0.735\linewidth}

\AtBeginEnvironment{quote}{\setlength{\emergencystretch}{1em}}

\setteamabstractlogoautosize{false}
\setteamabstractlogoscale{1.0}
\setteamlogofile{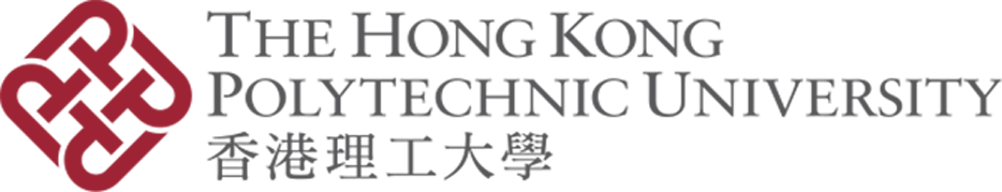}
\setteamtoplogoheight{1.0cm}
\addteamtoprightlogo{polyu_logo.png}{1.0cm}
\setteamtopseparatorcolor{teamred}

%% file: styles/common.tex
\AtBeginDocument{\let\cite\citep}

\newcommand{\PaperForICLR}[1]{#1}
\newcommand{\PaperForArxiv}[1]{}
\newcommand{\PaperFloatBarrier}{}
\newcommand{\BeginPaperFigure}[1]{\begin{figure*}[#1]}
\newcommand{\BeginPaperTable}[1]{\begin{table*}[#1]}
\newcommand{\BeginPaperSingleTable}[1]{\begin{table}[#1]}
\newcommand{\BeginPaperSingleFigure}[1]{\begin{figure}[#1]}
\newcommand{\PaperQualityFigureWidth}{0.96\linewidth}
\newcommand{\PaperQualityCaption}[1]{\captionof{figure}{#1}}
\newcommand{\BeginPaperWrapTable}[2]{\begin{wraptable}{#1}{#2}}
\newcommand{\BeginPaperCoordinationTable}{\begin{wraptable}{r}{0.5\textwidth}}
\newcommand{\EndPaperCoordinationTable}{\end{wraptable}}
\newcommand{\PaperCoordinationTableWidth}{\linewidth}
\newcommand{\PaperTableFont}{\small}
\newcommand{\PaperWideTableSpacing}{1.5pt}
\newcommand{\PaperAppendixTableFont}{\fontsize{8}{10}\selectfont}
\newcommand{\PaperInterfaceHeight}{0.64\textheight}
\newcommand{\PaperNavigationExampleWidth}{0.85\textwidth}

%% file: metadata.tex
\newcommand{\PaperTitle}{RG-VLN: Benchmarking Underspecified Request Grounding in Vision-Language Navigation}

\newcommand{\PaperAuthors}[5]{%
  #1{1}{Jiaru Zhong}#2%
  #1{1}{Yuxiang Yang}#2%
  #1{2}{Wei Cui}#2%
  #4{1}{Junliang Chen}#2%
  #1{3}{Jingbo Zhang}#3%
  #4{1}{Huaiyuan Xu}#2%
  #1{4}{Jiahui Xu}#2%
  #1{2}{Yijie Guo}#2%
  #1{1}{Yi Wang}#2%
  #1{5}{Qiang Zhang}#2%
  #5{1}{Lap-Pui Chau}%
}

\newcommand{\PaperAffiliations}[3]{%
  #1{1}{The Hong Kong Polytechnic University}#2%
  #1{2}{X-Humanoid}#2%
  #1{3}{Robotics X, Tencent}#3%
  #1{4}{The University of Hong Kong}#2%
  #1{5}{University of Science and Technology of China}%
}

\newcommand{\PaperAuthorName}[2]{#2}
\newcommand{\PaperCorrespondingAuthorNote}{Corresponding authors.}
\DeclareRobustCommand{\PaperProjectPage}{\url{https://metarobo.github.io/RG-VLN/}}

%% file: sections/abstract.tex
Vision-language navigation (VLN) and embodied navigation benchmarks span specified goals, route instructions, target descriptions, and user intentions. In everyday interaction, users may express an underspecified request that combines intent, multiple entities, and partial spatial cues while providing incomplete navigation information. Fulfilling such requests jointly requires target grounding, spatial reasoning, and route planning from the request and online observations. We formulate this complementary setting as \textbf{Request Grounding VLN}.
To bridge this research gap, we introduce \textbf{RG-VLN}, a benchmark with over 6,000 episodes across MP3D and HM3D scenes, with both VLM-generated and human-written requests. RG-VLN associates trajectories with detailed route instructions, route-preserving paraphrases, and underspecified requests containing progressively less route information, thereby enabling controlled analysis of navigation specification. Replacing detailed instructions with underspecified requests reduces the success rates of representative VLN methods by 68.5\%--74.3\%, whereas route-preserving paraphrases cause only minor changes. Performance is also consistently lower for requests with lower navigation-detail density, indicating that reduced navigation specification is a major source of difficulty.
Building on these findings, we further propose \textbf{HiNav}, a hierarchical framework that connects request reasoning with navigation execution through closed-loop, scene-grounded textual guidance. This interface resolves request ambiguity from observations and enables existing VLN policies to serve as plug-and-play executors. It achieves the highest success rate across all RG-VLN splits, outperforming the strongest baseline by 7.2\%--21.2\% relatively.

%% file: sections/body.tex
\input{sections/introduction}
\PaperFloatBarrier
\input{sections/related_work}
\input{sections/benchmark}
\PaperFloatBarrier
\input{sections/method}
\PaperFloatBarrier
\input{sections/experiment}
\PaperFloatBarrier
\input{sections/conclusion}

\input{sections/statements}

%% file: sections/introduction.tex
\section{Introduction}
\label{sec:intro}

Embodied navigation requires agents to interpret task specifications and act in complex environments. Existing embodied navigation tasks differ substantially in how navigation objectives are communicated, spanning goal-specified navigation, route-oriented VLN, target-oriented navigation, and intent-driven navigation~\cite{habitatchallenge2023,anderson2018vision,qi2020reverie,zhu2021soon,wang2023find,qian2026intentionnav,wang2025navrag}. Among them, vision-language navigation (VLN) studies navigation from natural-language inputs, ranging from detailed route instructions to increasingly high-level language guidance.

However, everyday users may issue underspecified requests that combine intent, multiple entities, and partial spatial cues without providing complete navigation information. As illustrated in Fig.~\ref{fig:teaser}, a user may ask, ``Could you please check if I left my phone on the sofa? It is on your left,'' rather than describing every action leading to the destination. Such a request provides useful semantic and spatial cues, yet the intended target must still be grounded in the scene ~\cite{hou2026detany4d} and the route must be inferred from online observations as the agent acquires new visual evidence during navigation.

\BeginPaperFigure{t}
    \centering
    \includegraphics[width=0.95\textwidth]{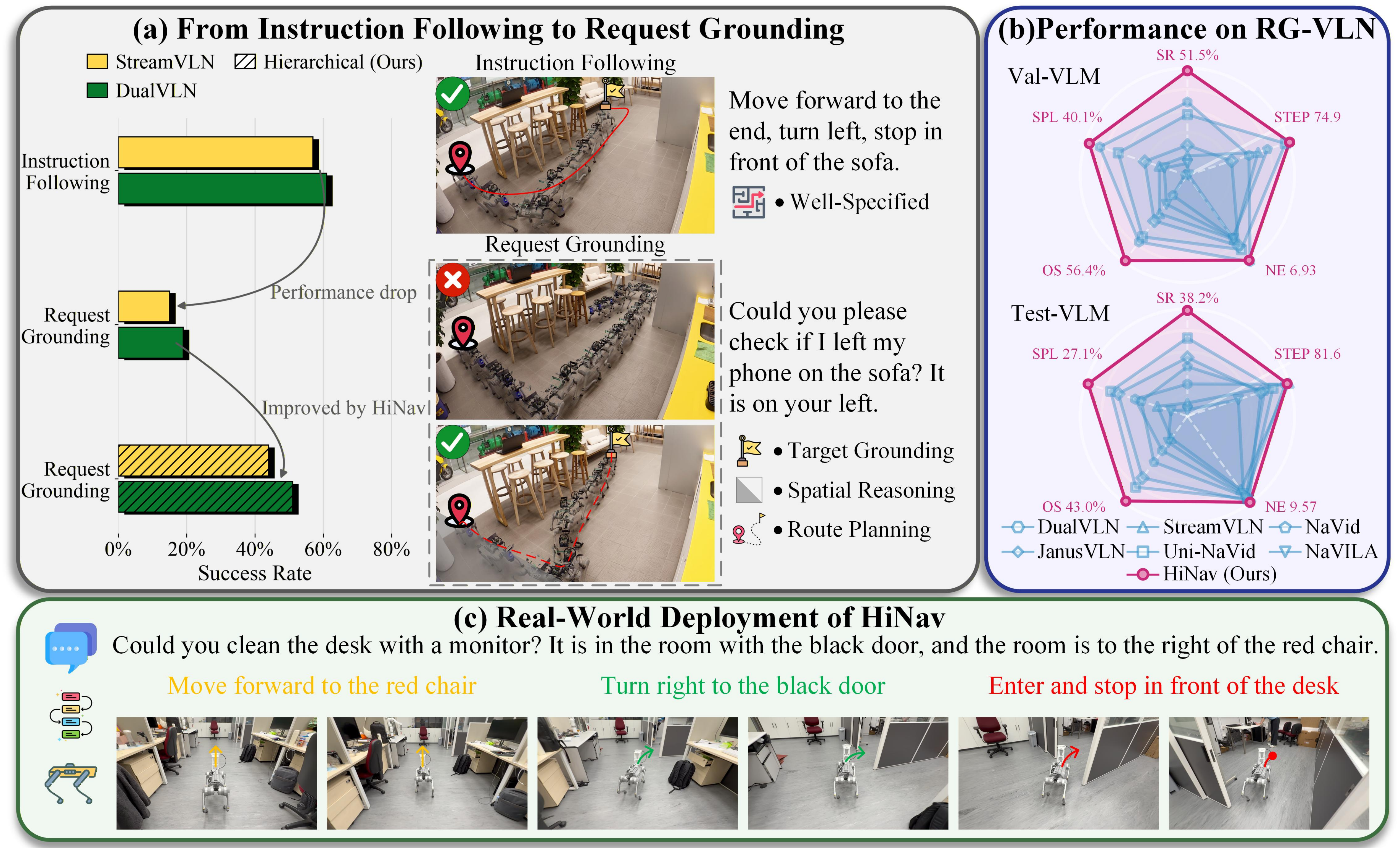}
    \caption{Overview of Request Grounding VLN. (a) The shift from detailed instructions to underspecified requests requires target grounding, spatial reasoning, and route planning from incomplete information.
    On the RG-VLN benchmark, existing VLN methods suffer significant SR drops while HiNav improves their performance through closed-loop textual guidance.
    (b) HiNav achieves the highest SR and OSR across the MP3D-Val-VLM and HM3D-Test-VLM splits of RG-VLN. 
    (c) Real-world experiments show that HiNav can ground requests and execute navigation on a physical robot.}
    \label{fig:teaser}
    \ifdefined\iclrfinalcopy
        \vspace{-6pt}
    \fi
\end{figure*}

We formulate this setting as \textbf{Request Grounding VLN}, where an agent must jointly perform target grounding, spatial reasoning, and route planning from an underspecified everyday request and online visual observations. We further instantiate this setting in continuous environments, where agents navigate from egocentric observations using primitive actions rather than selecting among predefined navigable viewpoints.
To make this setting measurable at scale, we introduce \textbf{RG-VLN}, a benchmark spanning MP3D~\cite{chang2017matterport3d} and HM3D~\cite{ramakrishnan2021hm3d}, with approximately 5,000 validation episodes, more than 1,000 test episodes, and over 200 episodes with independently human-written requests. For matched trajectories, RG-VLN pairs detailed route instructions, route-preserving paraphrases, and underspecified requests, enabling controlled comparison while keeping the scene, trajectory, and target fixed. Matched-trajectory experiments show that route-preserving paraphrases cause only minor performance changes, whereas replacing detailed instructions with underspecified requests reduces the success rates of representative VLN methods by 68.5\%--74.3\%. Performance is also lower for requests with lower navigation-detail density, while human evaluation shows that VLM-generated requests closely align with human-written ones. Together, these results indicate that reduced navigation specification, rather than superficial linguistic variation, is a major source of difficulty.

To address this challenge, we further propose \textbf{HiNav}, a hierarchical framework that connects request reasoning with navigation execution through closed-loop, scene-grounded textual guidance. A Request Reasoner resolves target ambiguity from selected observations and generates short-horizon textual subtasks that can be directly followed by a VLN Executor. This plug-and-play interface yields SR gains of 29.3 and 31.3 percentage points with frozen StreamVLN~\cite{wei2026streamvln} and DualVLN~\cite{wei2026ground}, respectively. Across RG-VLN, HiNav achieves the highest success rate on all splits, outperforming the strongest baseline by 7.2\%--21.2\% relatively. We further demonstrate zero-shot deployment on a physical robot.

Our main contributions are summarized as follows:

\begin{itemize}

    \item We formulate Request Grounding VLN, a navigation setting that jointly requires target grounding, spatial reasoning, and route planning from underspecified everyday requests with incomplete navigation information.

    \item We introduce RG-VLN, containing over 6,000 episodes across MP3D and HM3D with multiple trajectory and instruction sources.

    \item Through matched-trajectory intervention and request-detail density analysis, we show that reduced navigation specification poses a substantial challenge to existing VLN methods.

    \item We propose HiNav, which connects request reasoning and navigation execution through closed-loop, scene-grounded textual subtask guidance, enabling plug-and-play reuse of existing VLN executors.

\end{itemize}

%% file: sections/related_work.tex
\section{Related Work}
\label{sec:related}

\subsection{Task Specifications in Embodied Navigation}

Embodied navigation tasks differ in how goals and navigation information are specified. Goal-specified navigation provides the goal directly: PointNav supplies a geometric destination~\cite{cai2025navdp,peng2025bench2freead}, while ObjectNav specifies a semantic category and requires exploration to find a suitable instance~\cite{habitatchallenge2023,yokoyama2024hm3d,huang2026guided}. Route-oriented VLN, including R2R and VLN-CE, uses language primarily to guide the agent along a route~\cite{anderson2018vision,krantz2020beyond}. ULN extends this setting to reduced or coarsened route instructions~\cite{feng2022uln}. NavBind~\cite{sun2026navbind} diagnoses instruction--action binding
by varying route instructions at shared forks under fixed navigation contexts.
Target-oriented navigation, exemplified by REVERIE~\cite{qi2020reverie} and SOON~\cite{zhu2021soon}, uses high-level descriptions to identify a target or scene referent. Agents must interpret these descriptions, explore the environment, and ground the target without step-by-step route guidance. Language primarily identifies the target referent in these tasks, whereas RG-VLN requires grounding the intended target from an everyday request with partial spatial guidance. REVERIE and SOON operate on navigation graphs, while RG-VLN uses ego observations and primitive actions in continuous environments.

Intent-driven navigation uses language to express a human need, intention, or request. DDN~\cite{wang2023find} and IntentionNav~\cite{qian2026intentionnav} primarily leave the semantic object goal unspecified: they infer a suitable object goal from an implicit need or intention and then search for an instance in the scene. NavRAG~\cite{wang2025navrag} also starts from user demands, but uses retrieved scene context to construct informative navigation instructions. RG-VLN is closest to this line of work, but differs in what remains unspecified. While DDN and IntentionNav infer semantic object goals and NavRAG constructs informative navigation instructions, RG-VLN evaluates navigation directly from an underspecified everyday request with incomplete navigation information. This requires joint target grounding from the request and scene, spatial reasoning over partial cues, and route planning based on online observations.

\subsection{VLN Reasoning and Execution}

Recent VLN methods increasingly use vision-language models (VLMs) for zero-shot instruction interpretation~\cite{zhou2024navgpt,peng2026memory}, spatial reasoning~\cite{yin2025unigoal,jiang2025spatialgpt,wang2026recurnav}, and planning~\cite{chen2024mapgpt,qiao2025open}. Other methods further fine-tune VLMs on navigation trajectories to predict actions directly~\cite{zhang2024navid,zhang2025mapnav,cheng2024navila,zhang2024uni,wei2026streamvln,wang2025trackvla,zeng2026janusvln}, yielding strong end-to-end executors for specified goals and routes.
Recent dual-system methods further decouple high-level reasoning from low-level execution. DualVLN~\cite{wei2026ground} grounds intermediate pixel goals with a VLM and executes them using a diffusion policy, while TIC-VLA~\cite{huang2026ticvla} connects a reasoning VLM and an action expert through latent semantic features. SeqWalker~\cite{han2026seqwalker} dynamically selects sub-instructions from a specified long instruction for low-level execution. VLN-Copilot~\cite{qiao2024copilot} uses uncertainty-triggered LLM assistance to generate supplementary guidance from historical scene descriptions. InstructNav~\cite{long2024instructnav} translates semantic plans into navigation decisions through an explicit map-based system. IDEAL-VLN~\cite{xin2026idealvln} decomposes given navigation instructions into semantic anchors and aligns them with actions. HiNav focuses on grounding underspecified requests: request-conditioned visual history selection supports iterative inference of the intended target and missing route cues, while closed-loop textual subtasks provide a plug-and-play interface to pretrained VLN executors.

%% file: sections/benchmark.tex
\BeginPaperFigure{t}
    \centering
    \includegraphics[width=0.99\linewidth]{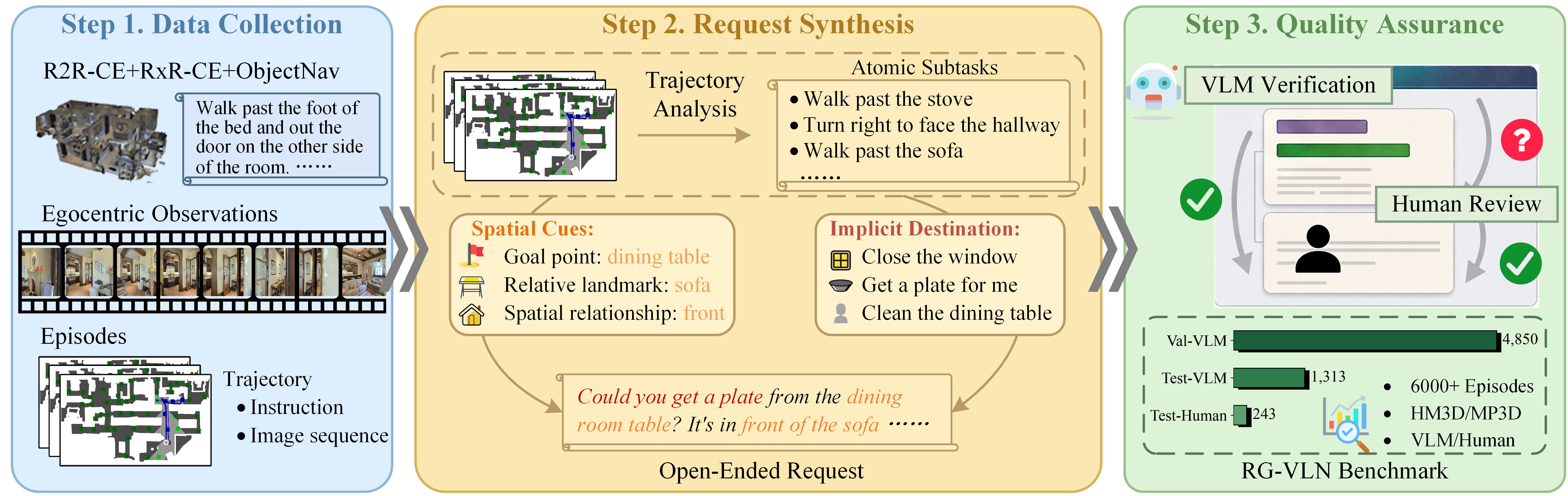}
    \caption{RG-VLN construction pipeline. Diverse trajectories are converted into underspecified requests through route decomposition, spatial grounding, and intent abstraction, followed by automatic verification and human review.}
    \label{fig:benchmark_pipeline}
\end{figure*}

\section{RG-VLN Benchmark}
\label{sec:benchmark}

RG-VLN makes Request Grounding VLN measurable at scale while preserving diversity and quality. It combines diverse trajectories, scenes, and request sources. To reduce annotation cost, we use a VLM-assisted construction pipeline (Fig.~\ref{fig:benchmark_pipeline}) tailored to RG-VLN: it converts trajectories into underspecified requests through route decomposition, spatial grounding, and intent abstraction, followed by automatic verification and targeted human review. Human evaluation in Fig.~\ref{fig:instruction_quality} shows that VLM-generated requests are closely aligned with human-written requests.

\subsection{Task Definition}
\label{subsec:task_definition}
In Request Grounding VLN, an agent is given an underspecified everyday request $I$, which the benchmark associates with a specific endpoint in the current scene. At step $t$, the agent observes a monocular RGB image $o_t$ and predicts a navigation action according to
\begin{equation}
    \pi: (I, o_{1:t}) \longmapsto a_t \in \mathcal{A},
    \quad
    \tau_{\pi} = (a_1, \ldots, a_T),
\end{equation}
where $\mathcal{A} =$ \{Move Forward, Turn Left, Turn Right, Stop\} and the final action $a_T$ is Stop. An episode is successful when the agent stops within the prescribed distance of the request-grounded endpoint. The request $I$ expresses an everyday intent and may mention multiple entities or partial spatial relations, but does not provide a complete route. Its semantic destination may be apparent or expressed indirectly; jointly performing target grounding, spatial reasoning, and route planning from $I$ and online observations is required in either case.

\subsection{Construction Pipeline}
\label{subsec:benchmark_pipeline}
Construction comprises three stages: data collection, request synthesis, and quality assurance. We use Qwen3-VL-235B-A22B \cite{bai2025qwen3vl} for VLM-based synthesis and verification.

\noindent\textbf{Data Collection.}
We replay reference trajectories in Habitat \cite{savva2019habitat} with MP3D and HM3D scenes. MP3D trajectories are selected from the validation-unseen splits of R2R-CE and RxR-CE within VLN-CE~\cite{krantz2020beyond} and retain their paired route instructions. HM3D trajectories are independently generated by a shortest-path follower from ObjectNav~\cite{habitatchallenge2023} start and goal locations. For each episode, we record egocentric RGB observations and actions. Following NaVILA \cite{cheng2024navila}, consecutive identical actions are merged to produce a compact visual sequence for request generation.

\noindent\textbf{Request Synthesis.}
Directly prompting a VLM to write a request from raw image sequences can introduce hallucinated landmarks or unstable goals. To improve grounding, each trajectory is first decomposed into grounded atomic subtasks that summarize local movement and landmark relations. The VLM then analyzes these subtasks together with the visual context to synthesize natural human requests that remain grounded to the benchmark endpoint, preserve key spatial relations, and avoid complete action-level route descriptions. Multiple request variants are generated for each trajectory to improve linguistic diversity while keeping the endpoint fixed.

\noindent\textbf{Quality Assurance.}
We use a two-stage quality assurance process to maintain request quality while minimizing manual effort. First, generated requests are iteratively verified by the VLM for target consistency, spatial correctness, and trajectory compatibility. If inconsistencies are detected, the VLM revises the request and re-evaluates the output for up to three cycles. Second, flagged samples are independently reviewed by two human annotators, with each correction or rejection cross-checked. In total, 16.7\% of generated samples enter human review; 21.4\% of the flagged samples are corrected, and the remainder are removed. This process retains requests with consistent endpoints and valid spatial cues.

\subsection{Benchmark Splits}
\label{subsec:benchmark_splits}
RG-VLN has three complementary splits with different scene, trajectory, and request sources.

\noindent\textbf{MP3D-Val-VLM (4,850 episodes).}
VLM-generated requests are grounded to VLN-CE trajectories in unseen MP3D scenes. Because each request is paired with the original route instruction on the same scene, endpoint, and path, this split supports controlled matched-trajectory comparisons.

\noindent\textbf{HM3D-Test-VLM (1,313 episodes).}
VLM-generated requests are grounded to HM3D trajectories from ObjectNav tasks. This split evaluates scene and trajectory transfer beyond VLN-CE paths.

\noindent\textbf{HM3D-Test-Human (243 episodes).}
For each trajectory sample from the HM3D-Test, three human annotators independently write one request after viewing the trajectory image sequence, implying the unique endpoint through natural intent and spatial cues. This split evaluates generalization to independently written language.
More dataset statistics are provided in Appendix~\ref{sec:sp_benchmark_stats}.

%% file: sections/method.tex
\PaperForICLR{\input{algorithms/hinav}}

\section{HiNav: Hierarchical Navigation}
\label{sec:method}

HiNav addresses Request Grounding VLN through an explicit textual interface between a Request Reasoner and a VLN Executor. The Reasoner converts an underspecified request and accumulated visual evidence into short-horizon, scene-grounded textual guidance, which is refreshed in closed loop as new observations arrive. Because the interface is expressed in natural language, existing instruction-following VLN policies can be reused as plug-and-play executors without modifying their core architectures. A dual-similarity history grounding module further selects request-relevant observations for the Reasoner.

\subsection{Closed-Loop Inference Pipeline}
At inference time, HiNav alternates between request reasoning and action execution through scene-grounded textual guidance. As summarized in Algorithm~\ref{alg:hinav}, a slow Request Reasoner infers the destination and missing route cues, while a fast VLN Executor translates the generated guidance into primitive actions.
\PaperForArxiv{\input{algorithms/hinav}}

At replanning round $k$, which begins at navigation step $t$, HiNav first selects a compact visual memory $M_t$ and then generates the next subtask guidance $g_k$:
\begin{equation}
    M_t = K(I, o_{1:t}), \qquad
    g_k = R_{\theta}(I, o_t, M_t),
\end{equation}
where $I$ is the original request, $K$ is the history-selection function, and $R_{\theta}$ is the Request Reasoner. A VLN Executor $E_{\phi}$ receives $g_k$ as its language instruction and predicts a short action sequence:
\begin{equation}
    a_{t:t+H_a-1} = E_{\phi}(g_k, o_t, h_t),
\end{equation}
where $h_t$ denotes the executor-specific navigation history and $H_a$ is its action-prediction horizon. The guidance describes the next action, spatial relation, and landmark rather than a full episode plan. New observations update the history after execution, allowing the Reasoner to revise its guidance when landmarks appear or the trajectory deviates. By default, the Reasoner updates every four executed steps, while Uni-NaVid predicts four actions and refreshes them every two steps following its original strategy \cite{zhang2024uni}.

Because $g_k$ is natural language, the same Reasoner can guide different instruction-following policies without architecture changes or parameter updates. We instantiate the Reasoner with Qwen3-VL-8B \cite{bai2025qwen3vl} and use Uni-NaVid \cite{zhang2024uni} as the default Executor.

\PaperForICLR{\input{tables/abstraction_analysis}}

\subsection{Dual-Similarity History Grounding}
\label{subsec:keyframe}
The Request Reasoner needs historical evidence without processing the full stream. Dual-Similarity History Grounding (DS-HG) constructs a bounded memory $M_t$ that combines temporal coverage with request relevance. Let $f_I$ and $f_T$ denote the image and text encoders of a pretrained CLIP model \cite{radford2021learning}. For each observation $o_i$, adjacent-frame similarity $c_i=\cos(f_I(o_{i-1}),f_I(o_i))$ captures visual continuity, while request relevance $q_i=\cos(f_I(o_i),f_T(I))$ identifies task-relevant evidence. As detailed in Algorithm~\ref{alg:hinav}, DS-HG segments history using normalized $\bar c_i$, allocates frames in proportion to segment length, and retains the most relevant candidates under the $N_{\max}$-frame budget. The resulting memory preserves temporal coverage and prioritizes request-relevant observations. We set $N_{\min}=8$ for target coverage and $N_{\max}=36$ for memory capacity.

\PaperForArxiv{\clearpage\input{tables/abstraction_analysis}}
\subsection{Training}
\label{subsec:training}
Training the Reasoner and Executor requires temporally aligned subtask descriptions and actions, which are not available in existing VLN training data. We synthesize this supervision from R2R-CE training trajectories \cite{krantz2020beyond}: each underspecified request serves as $I$, while aligned subtasks and actions provide prediction targets. Training scenes are disjoint from all RG-VLN evaluation scenes, and no intermediate annotations from evaluation episodes are used. The training set contains 9,927 episodes and approximately 420K image--action pairs. The Reasoner and the default Executor are fine-tuned independently as next-token prediction models. At a subtask boundary $t$, the Reasoner receives $(I,o_t,M_t)$ and predicts $g_k$ using only observations available up to $t$, while the Executor receives $(g_k,o_t,h_t)$ and predicts the next four actions. Details of dataset construction and optimization are provided in Appendix~\ref{sec:sp_implementation}.

%% file: algorithms/hinav.tex
\begingroup
\makeatletter
\let\originalAlgorithmStyle\fs@ruled
\def\fs@ruled{%
  \originalAlgorithmStyle
  \PaperForICLR{\def\@fs@post{\kern2pt\hrule\relax\vspace{-8pt}}}%
}
\makeatother
\PaperForICLR{\begin{algorithm}[t]}%
\PaperForArxiv{\begin{algorithm}[!tp]}%
\caption{Closed-Loop Inference in HiNav}
\label{alg:hinav}
\textbf{Input}: Request $I$; CLIP encoders $f_I,f_T$; Request Reasoner $R_\theta$;
Executor $E_\phi$; guidance interval $H_r$; executor refresh interval $H_e$;
action horizon $H_a$; similarity threshold $\tau$\\
\textbf{Output}: Action trajectory $\mathcal{A}$
\begin{algorithmic}[1]
\STATE Observe $o_1$; $t \leftarrow 1$, $k \leftarrow 0$,
$h_t \leftarrow \emptyset$, $\mathcal{A} \leftarrow \emptyset$,
$B \leftarrow \emptyset$
\WHILE{the episode is not terminated}

    \IF{$t=1$ \OR $(t-1)\bmod H_r = 0$}
        \STATE $c_i \leftarrow \cos(f_I(o_{i-1}),f_I(o_i))$,
        for $2 \leq i \leq t$
        \STATE $q_i \leftarrow \cos(f_I(o_i),f_T(I))$,
        for $1 \leq i \leq t$
        \STATE $\bar{c}_{2:t} \leftarrow \mathrm{Normalize}(c_{2:t})$;
        $\mathcal{S}_t \leftarrow
        \mathrm{Split}(o_{1:t}; \bar{c}_i < \tau)$
        \STATE $m_S \leftarrow
        \max(1,\mathrm{round}(|S|N_{\max}/t))$,
        $S \in \mathcal{S}_t$
        \STATE $\mathcal{C}_t \leftarrow
        \bigcup_{S\in\mathcal{S}_t}
        \mathrm{Top}_{m_S}(S;q_i)$
        \STATE Keep the top-$N_{\max}$ frames in $\mathcal{C}_t$ by $q_i$
        \STATE $M_t \leftarrow$ kept frames in temporal order
        \STATE $k \leftarrow k+1$; $g_k \leftarrow R_\theta(I,o_t,M_t)$
    \ENDIF

    \IF{$t=1$ \OR $(t-1)\bmod H_e = 0$}
        \STATE $B \leftarrow
        \mathrm{Queue}\!\left(E_\phi(g_k,o_t,h_t;H_a)\right)$
    \ENDIF

    \STATE $a_t \leftarrow \mathrm{PopFront}(B)$; execute $a_t$ and observe $o_{t+1}$
    \STATE $h_{t+1} \leftarrow \mathrm{Update}(h_t,o_t,a_t)$;
    $\mathcal{A} \leftarrow \mathcal{A} \mathbin{\|} a_t$; $t \leftarrow t+1$

\ENDWHILE
\STATE \textbf{return} $\mathcal{A}$
\end{algorithmic}
\end{algorithm}
\endgroup

%% file: tables/abstraction_analysis.tex
\BeginPaperTable{t}
\caption{Performance across semantic-aware request densities on all 4,850 MP3D-Val-VLM episodes, grouped by the number of unique landmarks and spatial relations per unit geodesic distance. SR, SPL, and OSR are percentages, and NE is in meters. The best and next distinct results in each column are \textbf{bold} and \underline{underlined}, respectively.}
    \label{tab:abstraction_analysis}
    \centering
    \PaperTableFont
    \setlength{\tabcolsep}{\PaperWideTableSpacing} 
    \begin{tabular}{lcccccccccccc}
        \toprule
        & \multicolumn{4}{c}{\textbf{High Density}}
        & \multicolumn{4}{c}{\textbf{Medium Density}}
        & \multicolumn{4}{c}{\textbf{Low Density}} \\
        \cmidrule(lr){2-5} \cmidrule(lr){6-9} \cmidrule(lr){10-13}
        \textbf{Method}
        & \textbf{SR}$\uparrow$ & \textbf{SPL}$\uparrow$ & \textbf{OSR}$\uparrow$ & \textbf{NE}$\downarrow$
        & \textbf{SR}$\uparrow$ & \textbf{SPL}$\uparrow$ & \textbf{OSR}$\uparrow$ & \textbf{NE}$\downarrow$
        & \textbf{SR}$\uparrow$ & \textbf{SPL}$\uparrow$ & \textbf{OSR}$\uparrow$ & \textbf{NE}$\downarrow$ \\
        \midrule
        NaVid \cite{zhang2024navid} & 30.3 & 23.3 & 45.4 & 6.14 & 21.2 & 18.2 & 30.5 & 8.09 & 15.0 & 12.8 & 21.0 & 11.4 \\
        Uni-NaVid \cite{zhang2024uni} & 49.2 & \underline{39.9} & 62.6 & 5.55 & 41.9 & 37.3 & 48.6 & 6.91 & 28.9 & 25.3 & \underline{34.2} & 10.2 \\
        StreamVLN \cite{wei2026streamvln} & 33.7 & 28.0 & 52.4 & 6.56 & 29.2 & 26.1 & 38.1 & 7.86 & 19.9 & 18.0 & 26.4 & 11.2 \\
        NaVILA \cite{cheng2024navila} & 33.5 & 29.3 & 48.6 & 6.50 & 24.2 & 22.3 & 32.4 & 8.11 & 17.4 & 16.1 & 23.8 & 11.5 \\
        JanusVLN \cite{zeng2026janusvln} & 39.7 & 35.1 & 55.8 & 5.93 & 30.1 & 27.2 & 39.6 & 7.75 & 20.5 & 18.9 & 28.3 & 10.7 \\
        DualVLN \cite{wei2026ground} & \underline{52.5} & \textbf{45.1} & \underline{64.1} & \textbf{4.51} & \underline{44.6} & \underline{40.4} & \underline{49.6} & \textbf{6.17} & \underline{30.6} & \underline{27.8} & 34.1 & \textbf{9.50} \\
        \textbf{HiNav (Ours)} & \textbf{62.3} & \textbf{45.1} & \textbf{68.8} & \underline{4.77} & \textbf{52.6} & \textbf{42.6} & \textbf{56.8} & \underline{6.44} & \textbf{39.6} & \textbf{32.7} & \textbf{43.4} & \underline{9.57} \\
        \bottomrule
    \end{tabular}
\end{table*}

%% file: sections/experiment.tex
\PaperForICLR{\input{tables/overall_performance}}

\section{Experiments}
\label{sec:experiment}
\begingroup
\setlength{\intextsep}{6pt}
\PaperForICLR{\input{tables/instruction_intervention}}

In this section, we first diagnose why request grounding is difficult through request-detail density analysis and matched-trajectory interventions. Next, we evaluate whether HiNav closes this gap across all three splits, and validate the quality of VLM-generated requests through human evaluation. Finally, we analyze HiNav's design choices, including plug-and-play executor transfer, hierarchical learning, history grounding, and zero-shot real-world deployment. Additional analyses are provided in Appendix~\ref{sec:sp_results}.
\par\endgroup

\subsection{Experimental Setup}
\label{subsec:experimental_setup}

\noindent\textbf{Evaluation Sets.}
We use a fixed evaluation set derived from R2R-CE val-unseen trajectories and retained after request-quality verification. It contains 4,793 evaluation episodes in total across the three RG-VLN request variants and is shared by Table~\ref{tab:hierarchical_learning} and Tables~\ref{tab:component_ablation}--\ref{tab:sp_planner_executor_coordination}. For Tables~\ref{tab:instruction_intervention}--\ref{tab:executor_transfer}, we randomly sample 300 episodes from this set. Each sampled trajectory is paired with its original detailed route instruction, a route-preserving paraphrase, and an underspecified request. Tables~\ref{tab:abstraction_analysis}--\ref{tab:overall_performance} and Table~\ref{tab:hierarchical_learning} and Tables~\ref{tab:component_ablation}--\ref{tab:sp_planner_executor_coordination} aggregate results across the three RG-VLN request types unless otherwise specified; Table~\ref{tab:sp_perf_div} additionally provides a per-type breakdown. These request types are distinct from the three language conditions in the matched-request intervention.

\PaperForArxiv{\clearpage\input{tables/overall_performance}}
\noindent\textbf{Metrics.}
We report Success Rate (SR) and Success weighted by Path Length (SPL) as the primary metrics. An episode is successful if the agent stops within $3\,$m of the target. We additionally report Oracle Success Rate (OSR), Navigation Error (NE), and the number of executed steps (STEP).

\noindent\textbf{Baselines.}
We compare HiNav with NaVid \cite{zhang2024navid}, Uni-NaVid \cite{zhang2024uni}, StreamVLN \cite{wei2026streamvln}, NaVILA \cite{cheng2024navila}, JanusVLN \cite{zeng2026janusvln}, and the dual-system method DualVLN \cite{wei2026ground}. Details are provided in the appendix.

\subsection{Diagnosing the Difficulty of Request Grounding}
\label{subsec:instruction_diagnosis}
\noindent\textbf{Performance across Request-Detail Density.}
We examine how performance varies with the semantic navigation information available in a request. For request $I$ and reference trajectory $\tau$, we define semantic-aware request density as $D_{\mathrm{sem}}(I,\tau)=[N_{\mathrm{landmark}}(I)+N_{\mathrm{relation}}(I)]/L(\tau)$, where the numerator counts unique landmarks and spatial relations extracted using GPT-OSS-20B~\cite{openai2025gptoss}, and $L(\tau)$ is the geodesic path length. We group all 4,850 MP3D-Val-VLM episodes into low-, medium-, and high-density groups using this metric. Table~\ref{tab:abstraction_analysis} reveals a consistent relationship between semantic navigation information and performance: across all seven methods, SR decreases by 13.8--22.7 percentage points from the high-density to the low-density group. These results indicate that less semantic navigation guidance per unit distance is associated with lower navigation success.
\par

\PaperForArxiv{\input{tables/instruction_intervention}}
\noindent\textbf{Matched Request Intervention.}
On the fixed 300-episode sample drawn from the R2R-CE-derived evaluation set, we evaluate two representative methods with three language inputs grounded to the same reference path: the original VLN route instruction, a route-preserving paraphrase, and the RG-VLN request. Following the VLM-assisted procedure described in the benchmark construction, the paraphrase is prompted to change surface wording while preserving route information.
As reported in Table~\ref{tab:instruction_intervention}, route-preserving paraphrases lower SR by only 1.1\%--3.5\%, while RG-VLN requests reduce SR by 68.5\%--74.3\%. Together with the density trend, this controlled comparison supports reduced navigation specification, rather than surface wording alone, as a major source of difficulty in RG-VLN.

\PaperForICLR{\input{tables/transfer_learning_pair}}

\PaperForArxiv{\clearpage\input{tables/transfer_learning_pair}}
\subsection{Overall Performance}
\label{subsec:overall_performance}

We next evaluate the overall system performance on RG-VLN. As shown in Table~\ref{tab:overall_performance}, HiNav achieves the highest SR and OSR on all three RG-VLN splits, exceeding the strongest SR baseline by 21.2\%, 15.1\%, and 7.2\% on MP3D-Val-VLM, HM3D-Test-VLM, and HM3D-Test-Human, respectively.
The three splits establish complementary strengths: performance at scale, transfer across scene and trajectory sources, and generalization to independently written language. Fig.~\ref{fig:sim_visual} illustrates how HiNav grounds an open-ended request into scene-grounded subtasks and reaches the target.

\noindent\textbf{Generalization across Request Sources.}
To assess potential Qwen-specific stylistic coupling, we evaluate HiNav on human-, Qwen-, and InternVL-written requests on matched trajectories between HM3D-Test-Human and HM3D-Test-VLM (Appendix Table~\ref{tab:request_source_generalization}). SR differences are +1.7 percentage points (pp) for Human minus Qwen (95\% CI: [$-9.70$, $+13.26$] pp) and +1.6 pp for Qwen minus InternVL (95\% CI: [$-5.67$, $+8.73$] pp), with no significant differences detected. On HM3D-Test-Human, HiNav exceeds Uni-NaVid by 2.9 pp (43.2\% vs. 40.3\% SR). A paired bootstrap with 10,000 resamples yields a 95\% CI of [$-1.23$, $+7.00$] pp, with 89.8\% of resamples favoring HiNav. Although this interval includes zero, HiNav maintains an observed SR advantage on human-written requests and shows no observed bias toward Qwen-generated requests in these evaluations.
\par

\subsection{Benchmark Quality and Solvability}
\label{subsec:instruction_quality}
\PaperForICLR{\par\noindent\begin{minipage}[t]{0.50\textwidth}\vspace{0pt}}%
\noindent\textbf{Request Quality Evaluation.}
We validate VLM-generated requests through blind comparison with human-written counterparts, collecting 250 valid ratings per source. We also evaluate trajectory alignment with Qwen3-VL-Embedding \cite{li2026qwen3vlembedding}, computed as the cosine similarity between trajectory-video and request embeddings. \PaperForArxiv{\par\clearpage\BeginArxivQualityWrapFigure\centering\input{figures/instruction_quality}\end{wrapfigure}\noindent}As shown in Fig.~\ref{fig:instruction_quality}, VLM requests achieve comparable task validity ($3.98\pm0.79$ vs. $3.87\pm0.88$) and alignment ($0.555\pm0.057$ vs. $0.546\pm0.065$). When asked to identify which group was human-written, participants answered correctly in only 45.2\% of cases. To assess trajectory--request alignment independently of the Qwen family, we additionally use PE-AV-Large-16-frame~\cite{vyas2025peav}, an independently developed video--text embedding model. The average alignment scores are 0.146 for human-written requests and 0.156 for Qwen-generated requests, indicating comparable trajectory-alignment quality under an independent evaluator.
\PaperForICLR{\end{minipage}\hfill\begin{minipage}[t]{0.47\textwidth}\vspace{0pt}
    \input{figures/instruction_quality}
\end{minipage}}
\par

\noindent\textbf{Independent Verification of Request Quality.}
To address potential correlated errors from using the same VLM for generation and verification, we re-evaluate all automatically accepted requests using InternVL3.5-241B-A28B~\cite{wang2025internvl355}. This independent VLM assesses 96.7\% of the requests as valid. We further conduct an independent human audit of 400 randomly selected automatically accepted requests, of which 385 are judged valid. These results provide complementary evidence of annotation quality through cross-model verification and random human auditing.
\par

\input{tables/human_navigation}
\noindent\textbf{Independent Human Navigation Evaluation.}
Trajectory consistency alone does not guarantee that the intended destination can be independently recovered from a request. To directly assess benchmark solvability, three human participants independently control the agent in HabitatSim using only the given requests and online visual observations, without access to reference trajectories or ground-truth destinations. Across 99 valid navigation trials, participants successfully reach the annotated destinations in 86 trials (Table~\ref{tab:human_navigation}). These results indicate that the intended goals can generally be recovered from requests and online observations alone.
\subsection{Analysis of HiNav}
\label{subsec:hinav_analysis}
\noindent\textbf{Transfer across Frozen Executors.}
To test the generality of HiNav's textual interface and isolate the value of closed-loop guidance, we connect the same trained Reasoner to StreamVLN and DualVLN, retaining each executor's official frozen weights. We also evaluate a one-shot instruction expansion baseline: using only the initial visual observation and original request, HiNav's Reasoner generates a detailed, NavRAG-style route instruction~\cite{wang2025navrag}, which the frozen executor follows for the entire episode without subsequent replanning or instruction updates. All configurations use the same fixed 300-episode sample as the matched-request intervention. As shown in Table~\ref{tab:executor_transfer}, one-shot expansion raises StreamVLN's SR from 14.7\% to 34.0\% and DualVLN's from 19.3\% to 33.3\%, while HiNav achieves 44.0\% and 50.7\%, respectively. These results support the transferability of HiNav's textual interface and show that closed-loop, observation-grounded guidance provides additional benefits beyond one-time instruction enrichment.
\BeginPaperFigure{t}
    \centering
    \includegraphics[width=0.90\textwidth]{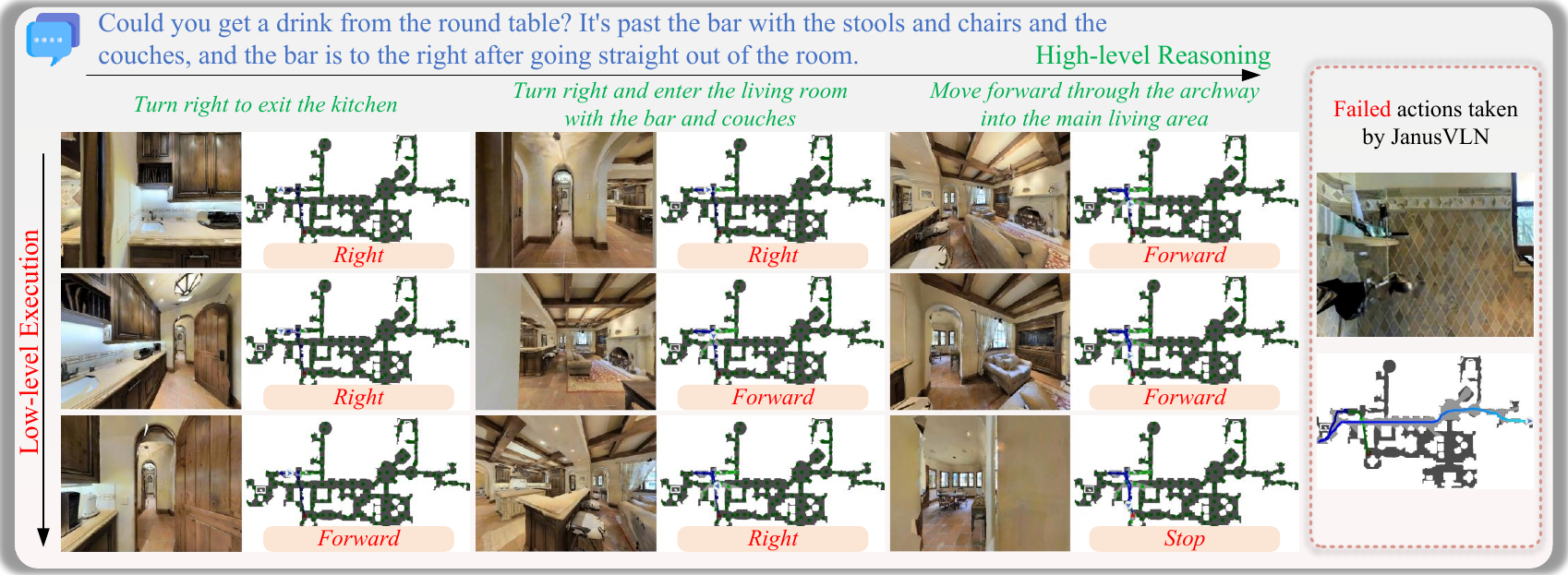}
    \PaperForICLR{\setlength{\abovecaptionskip}{1pt}}
    \caption{Qualitative simulation result. HiNav links high-level request reasoning with low-level execution to reach the intended destination, whereas JanusVLN deviates under the same request.}
    \label{fig:sim_visual}
\end{figure*}

\noindent\textbf{Analysis of the Hierarchical Learning.}
For the training-based ablations below, we use the same fixed R2R-CE-derived evaluation set of 4,793 episodes.
We compare direct and hierarchical adaptation using the same training episodes in Table~\ref{tab:hierarchical_learning}. Vanilla fine-tuning directly adapts Uni-NaVid from instruction following to request grounding using request--action pairs, yielding 26.7 SR compared with 30.7 for the original pretrained model.
Two factors help explain this degradation. First, on the original R2R instructions corresponding to our evaluation trajectories, fine-tuning reduces Uni-NaVid's SR from 52.1\% to 47.7\% (Appendix Table~\ref{tab:r2r_instruction_degradation}), indicating interference with pretrained instruction-following capabilities. Second, adapting to RG-VLN requires additional request grounding and spatial reasoning with limited supervision: our training set contains approximately 420K image--action pairs, compared with Uni-NaVid's 2.4M pretraining samples. On the same synthesized data, HiNav achieves 36.4\% SR versus 26.7\% for direct fine-tuning, suggesting that data quality alone cannot explain the degradation. Hierarchical decomposition provides structured intermediate supervision, easing joint adaptation of request understanding, high-level reasoning, and action prediction. Future work will scale up training data.
\par
\begingroup
\setlength{\intextsep}{6pt}
\input{tables/component_ablation}
\par
\noindent\textbf{History Grounding Ablation.}
We analyze the history-grounding component on the fixed R2R-CE-derived evaluation set of 4,793 episodes by comparing DS-HG with a sliding window, image-only selection, and request-only selection under the same memory capacity.
As shown in Table~\ref{tab:component_ablation}, DS-HG achieves the highest SR and SPL while using the fewest steps among all variants. These results indicate that both temporal coverage and request relevance are useful for estimating task progress.
\par\endgroup

\subsection{Real-World Deployment}
\label{subsec:real_world}
In physical indoor environments, HiNav grounds open-ended requests and reaches the intended destinations, demonstrating the feasibility of zero-shot physical deployment. Deployment and latency details appear in Appendix~\ref{subsec:real_world_details}.

%% file: tables/overall_performance.tex
\BeginPaperTable{t}
\caption{Overall performance on RG-VLN. For the pretrained baselines, this table evaluates off-the-shelf generalization to underspecified requests. SR, SPL, and OSR are reported in percentage points, and NE in meters. Within each split, the best results are \textbf{bold} and second-best \underline{underlined}.}
    \label{tab:overall_performance}
    \centering
    \PaperTableFont
    \setlength{\tabcolsep}{\PaperWideTableSpacing} 
    \begin{tabular}{lcccccccccccc}
        \toprule
        & \multicolumn{4}{c}{\textbf{MP3D-Val-VLM}} & \multicolumn{4}{c}{\textbf{HM3D-Test-VLM}} & \multicolumn{4}{c}{\textbf{HM3D-Test-Human}} \\
        \cmidrule(lr){2-5} \cmidrule(lr){6-9} \cmidrule(lr){10-13}
        \textbf{Method}
        & \textbf{SR}$\uparrow$ & \textbf{SPL}$\uparrow$ & \textbf{OSR}$\uparrow$ & \textbf{NE}$\downarrow$
        & \textbf{SR}$\uparrow$ & \textbf{SPL}$\uparrow$ & \textbf{OSR}$\uparrow$ & \textbf{NE}$\downarrow$
        & \textbf{SR}$\uparrow$ & \textbf{SPL}$\uparrow$ & \textbf{OSR}$\uparrow$ & \textbf{NE}$\downarrow$ \\
        \midrule
        NaVid \cite{zhang2024navid}
        & 22.2 & 18.1 & 32.3 & 8.55
        & 27.7 & 19.5 & 33.2 & 9.62
        & 35.4 & 25.0 & 44.4 & \underline{8.28} \\
        Uni-NaVid \cite{zhang2024uni}
        & 40.0 & 34.2 & 48.5 & 7.55
        & \underline{33.2} & \underline{24.1} & \underline{40.1} & \underline{9.51}
        & \underline{40.3} & 29.5 & \underline{49.4} & 8.43 \\
        StreamVLN \cite{wei2026streamvln}
        & 27.6 & 24.0 & 39.0 & 8.55
        & 19.0 & 16.5 & 25.4 & 10.9
        & 32.9 & 27.9 & 44.4 & 9.34 \\
        NaVILA \cite{cheng2024navila}
        & 25.1 & 22.6 & 34.9 & 8.70
        & 17.2 & 14.0 & 26.0 & 10.5
        & 33.3 & 27.9 & 42.0 & 8.80 \\
        JanusVLN \cite{zeng2026janusvln}
        & 30.1 & 27.1 & 41.2 & 8.12
        & 29.1 & 23.0 & 37.2 & \textbf{9.44}
        & 39.9 & \textbf{33.0} & 49.0 & \textbf{7.97} \\
        DualVLN \cite{wei2026ground}
        & \underline{42.5} & \underline{37.8} & \underline{49.2} & \textbf{6.73}
        & 23.6 & 20.6 & 28.9 & 10.3
        & 30.5 & 26.2 & 43.6 & 9.48 \\
        \textbf{HiNav (Ours)}
        & \textbf{51.5} & \textbf{40.1} & \textbf{56.4} & \underline{6.93}
        & \textbf{38.2} & \textbf{27.1} & \textbf{43.0} & 9.57
        & \textbf{43.2} & \underline{29.8} & \textbf{53.1} & 8.42 \\
        \bottomrule
    \end{tabular}

\end{table*}

%% file: tables/instruction_intervention.tex
\BeginPaperWrapTable{R}{0.5\textwidth}
\setlength{\abovecaptionskip}{2pt}
\caption{Matched request intervention on 300 episodes randomly sampled from the fixed R2R-CE-derived evaluation set. The three language-input columns evaluate the same episodes with different levels of navigation specification. All values are SR in percentage points.}
    \label{tab:instruction_intervention}
    \centering
    \PaperTableFont
    \setlength{\tabcolsep}{2pt}
    \begin{tabularx}{\linewidth}{@{}>{\raggedright\arraybackslash}Xccc@{}}
        \toprule
        \textbf{Method} & \textbf{VLN} & \textbf{Paraphrase} & \textbf{RG-VLN} \\
        \midrule
        StreamVLN & 57.0 & 55.0 & 14.7\\
        DualVLN & 61.3 & 60.7 & 19.3\\
        \bottomrule
    \end{tabularx}

\end{wraptable}

%% file: tables/transfer_learning_pair.tex
\BeginPaperSingleTable{!t}
    \begin{minipage}[t]{0.48\textwidth}
        \input{tables/executor_transfer}

    \end{minipage}\hfill
    \begin{minipage}[t]{0.48\textwidth}
        \input{tables/hierarchical_learning}

    \end{minipage}
\end{table}

%% file: tables/executor_transfer.tex
\caption{Transfer across frozen VLN Executors. Evaluation uses the same 300 episodes as Table~\ref{tab:instruction_intervention}. HiNav supplies subtask guidance to each frozen executor through the same textual interface. SR, SPL, and OSR are reported in percentage points, and NE in meters.}
    \label{tab:executor_transfer}
    \centering
    \PaperTableFont
    \setlength{\tabcolsep}{2pt}
    \begin{tabularx}{\linewidth}{@{}Xcccc@{}}
        \toprule
        \textbf{Executor} & \textbf{SR}$\uparrow$ & \textbf{SPL}$\uparrow$ & \textbf{OSR}$\uparrow$ & \textbf{NE}$\downarrow$  \\
        \midrule
        StreamVLN & 14.7 & 12.6 & 28.7 & 8.77  \\
        + One-shot expansion & 34.0 & 29.2 & 45.7 & 7.04 \\
        \textbf{+HiNav (Ours)} & 44.0 & 40.5  & 51.0  & 5.04   \\
        \midrule
        DualVLN & 19.3 & 16.5 & 29.3 & 7.11 \\
        + One-shot expansion & 33.3 & 29.1 & 41.7 & 6.56 \\
        \textbf{+HiNav (Ours)} & 50.7  & 46.6  & 54.7  & 4.36   \\
        \bottomrule
    \end{tabularx}

%% file: tables/hierarchical_learning.tex
\caption{Analysis of the hierarchical learning on the fixed R2R-CE-derived evaluation set of 4,793 episodes. All fine-tuning variants use the same training set of 9,927 episodes. SR, SPL, and OSR are reported in percentage points, and NE in meters. Best results are \textbf{bold} and second-best \underline{underlined}.}
    \label{tab:hierarchical_learning}
    \centering
    \PaperTableFont
    \setlength{\tabcolsep}{2pt}
    \begin{tabularx}{\linewidth}{@{}Xcccc@{}}
        \toprule
        \textbf{Method} & \textbf{SR}$\uparrow$ & \textbf{SPL}$\uparrow$ & \textbf{OSR}$\uparrow$ & \textbf{NE}$\downarrow$ \\
        \midrule
        Uni-NaVid & \underline{30.7} & \underline{27.2} & \underline{39.3} & \textbf{7.41} \\
        Vanilla fine-tuning & 26.7 & 21.5 & 38.3 & 8.29 \\
        \textbf{HiNav (Ours)} & \textbf{36.4} & \textbf{29.5} & \textbf{43.5} & \underline{7.49} \\
        \bottomrule
    \end{tabularx}

%% file: figures/instruction_quality.tex
    \centering
    \includegraphics[width=\PaperQualityFigureWidth]{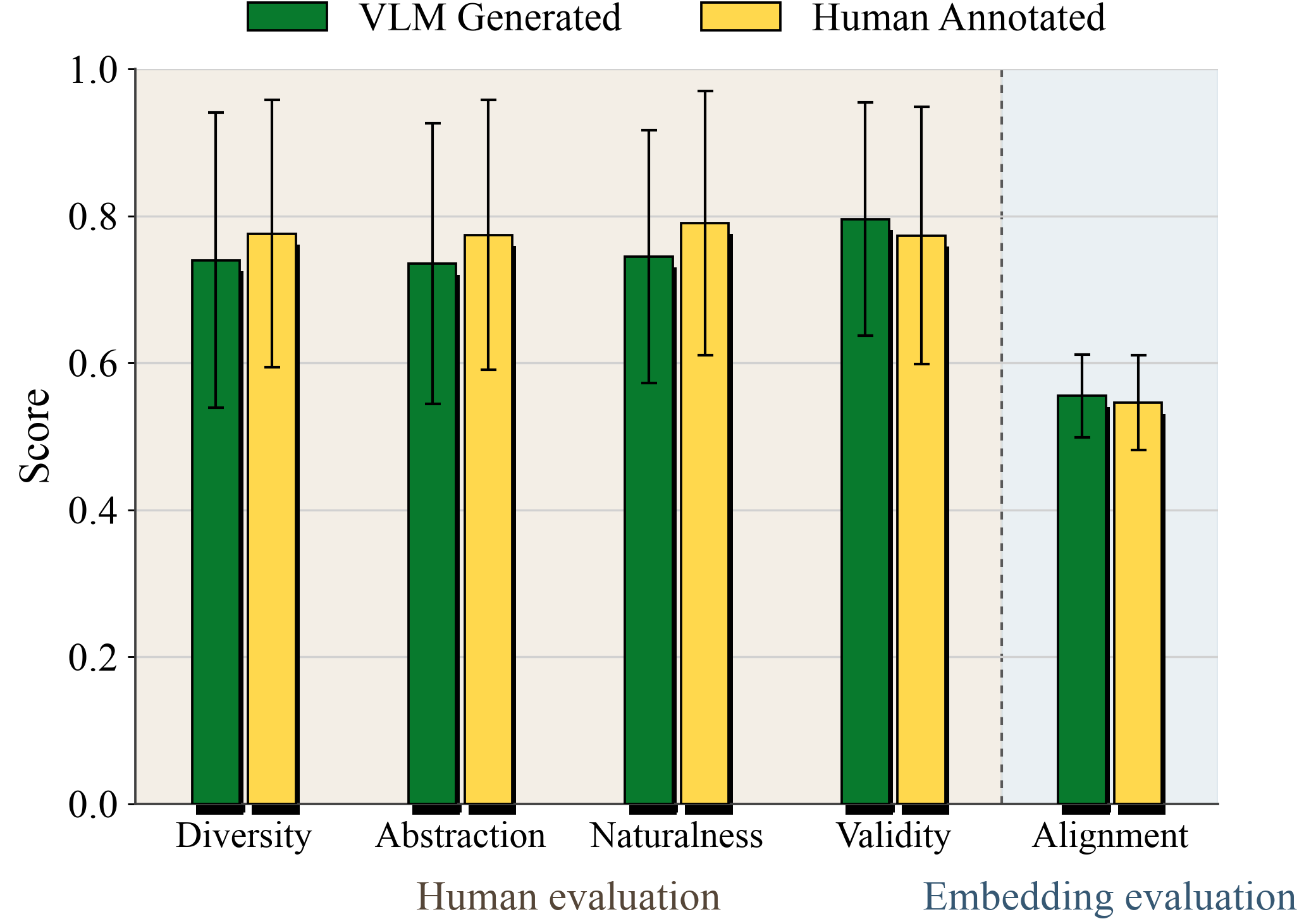}
    \PaperQualityCaption{Quality comparison between human-written and VLM-generated requests. Human-rating means and SDs are divided by 5. Error bars show SD. Alignment uses unscaled cosine similarity.}
    \label{fig:instruction_quality}

%% file: tables/human_navigation.tex
\BeginPaperWrapTable{r}{0.45\textwidth}
    \begingroup
    \centering
    \caption{Human navigation over 99 trials. SR, SPL, and OSR are in \%; NE is in meters.}
    \label{tab:human_navigation}
    \PaperTableFont
    \begin{tabular}{lcccc}
        \toprule
        Method & SR$\uparrow$ & SPL$\uparrow$ & OSR$\uparrow$ & NE$\downarrow$ \\
        \midrule
        Human & 86.9 & 65.7 & 88.9 & 2.26 \\
        \bottomrule
    \end{tabular}
    \endgroup
\end{wraptable}

%% file: tables/component_ablation.tex
\BeginPaperWrapTable{R}{0.5\textwidth}
\setlength{\abovecaptionskip}{2pt}
\caption{History grounding ablation on the fixed R2R-CE-derived evaluation set of 4,793 episodes. All variants use the same keyframe capacity.}
    \label{tab:component_ablation}
    \centering
    \PaperTableFont
    \setlength{\tabcolsep}{2pt}
    \begin{tabularx}{\linewidth}{@{}Xcccc@{}}
        \toprule
        \textbf{Configuration} & \textbf{SR}$\uparrow$ & \textbf{SPL}$\uparrow$ & \textbf{OSR}$\uparrow$ & \textbf{STEP}$\downarrow$ \\
        \midrule
        Sliding window & 29.3 & 20.5 & \textbf{50.2} & 122.5 \\
        Image similarity only & \underline{32.8} & \underline{24.9} & 38.9 & 89.4 \\
        Request similarity only & 31.9 & 22.6 & 35.8 & \underline{79.0} \\
        \textbf{DS-HG (Ours)} & \textbf{36.4} & \textbf{29.5} & \underline{43.5} & \textbf{67.6} \\
        \bottomrule
    \end{tabularx}
\end{wraptable}

%% file: sections/conclusion.tex
\section{Conclusion}
\label{sec:conclusion}
We formulate Request Grounding VLN as a complementary setting that jointly requires target grounding, spatial reasoning, and route planning from underspecified everyday requests with incomplete navigation information. RG-VLN evaluates this setting across MP3D and HM3D, multiple trajectory sources, and VLM-generated and human-written requests. Its matched-trajectory analysis reveals a substantial performance gap between detailed route instructions and underspecified requests. HiNav addresses this gap by connecting high-level request reasoning with low-level execution through scene-grounded subtask guidance. It achieves the highest success rate on every RG-VLN split and substantially improves frozen VLN executors through the same textual interface, establishing an effective and extensible foundation for open-ended request navigation.

%% file: sections/statements.tex
\subsubsection*{Acknowledgments}

The research was conducted in the JC STEM Lab of Machine Learning and Computer Vision, funded by The Hong Kong Jockey Club Charities Trust. It was partially supported by the Research Grants Council of the Hong Kong Special Administrative Region, China, under Project PolyU 15215824, and by the Global STEM Professorship Scheme of the Hong Kong Special Administrative Region.

\subsection*{Ethics statement}

This work involves human annotators for request collection and human evaluators for request-quality assessment. The study protocol was conducted in accordance with the relevant institutional research ethics requirements. All participants provided informed consent. No sensitive personal information was collected, and evaluation responses were stored anonymously. Participants were volunteers.

\subsection*{Reproducibility statement}

We provide detailed benchmark construction procedures, evaluation protocols, training and inference configurations, and model hyperparameters in Sections~\ref{sec:benchmark}--\ref{sec:experiment} and Appendix~\ref{sec:sp_implementation}. The prompts used for benchmark construction, training-data synthesis, and inference are provided in Appendix~\ref{sec:sp_prompt}, together with the human annotation and evaluation interfaces in Appendix~\ref{sec:sp_human_interfaces}. Code and benchmark annotations will be released to facilitate reproduction.

\subsection*{AI use statement}

We used Qwen3-VL to synthesize and verify navigation
requests and to generate training supervision, as described in
the main text and Appendix. Generated benchmark
requests underwent automated checks and targeted human review
following the procedures described in the benchmark construction
section. We also used OpenAI Codex to assist with refining the
presentation and adjusting LaTeX formatting.
The authors take responsibility for the final content of this work,
including all AI-assisted text and artifacts.

%% file: sections/appendix.tex
\noindent This Appendix accompanies the main text with additional implementation details, benchmark statistics, extended experimental results, and human-facing interface examples. Specifically, \cref{sec:sp_implementation} elaborates on technical configurations, \cref{sec:sp_benchmark_stats} analyzes the benchmark statistics, and \cref{sec:sp_results} presents extended quantitative analyses and qualitative visualizations. \cref{sec:sp_prompt} details the specific prompts utilized in our framework, and \cref{sec:sp_human_interfaces} presents the request annotation interface and the human evaluation interface used to assess request quality. Finally, \cref{sec:sp_conclusion} delineates the limitations of our current work and outlines potential directions for future research.

\section{More Implementation Details}
\label{sec:sp_implementation}

\subsection{Evaluation Metrics}
To comprehensively evaluate the navigation performance of baselines and our HiNav, we employ five standard metrics: 
\begin{itemize}
    \item Success Rate (SR): This is our primary evaluation metric. A navigation task is deemed successful only if the agent terminates within a $3\text{m}$ radius of the target location. Formally, for each episode, the success status is a binary value $\{0, 1\}$, and the SR is calculated as the average success across all episodes.
    \item Oracle Success Rate (OSR): This metric measures if the agent passes within $3\text{m}$ of the target at any point during its trajectory. Formally, for each episode, the oracle success status is a binary value $\{0, 1\}$, and the OSR is calculated as the average oracle success across all evaluation episodes.
    \item Success weighted by Path Length (SPL): This metric jointly considers navigation success and efficiency, defined as:
    \begin{equation}
        \mathrm{SPL} = \frac{1}{N_\mathrm{ep}} \sum S_i \frac{L_i}{\max(P_i, L_i)},
    \end{equation}
    where $S_i \in \{0, 1\}$ is a binary indicator of success for episode $i$, $L_i$ is the shortest path length to the target, and $P_i$ is the actual path length taken by the agent, $N_\mathrm{ep}$ is the total number of episodes in the validation set.
    \item Navigation Error (NE): This metric represents the average geodesic distance between the agent's final stopping point and the target destination across all evaluation episodes. It serves as an indicator of the termination precision.
    \item STEP: This metric indicates the average number of navigation steps taken by the agent from the start to termination across all evaluation episodes.
\end{itemize}
Among these metrics, SR, OSR, and SPL are higher-is-better metrics, indicating higher navigation success; conversely, NE and STEP are lower-is-better metrics, reflecting lower navigation error and motion cost.

\PaperForICLR{\input{figures/benchmark_statistics}}

\subsection{Baselines Configuration}
To evaluate the generalization and adaptability of state-of-the-art (SOTA) VLM-based methods to underspecified requests, we conduct a comprehensive benchmarking on our RG-VLN dataset, including:
\begin{itemize}
    \item NaVid \cite{zhang2024navid}: The inaugural video-based VLM for VLN, utilizing monocular RGB streams without reliance on explicit maps or odometry.
    \item NaVILA \cite{cheng2024navila}: A dual-system approach combining a VLM trained on diverse datasets, including real-world videos, simulated navigation, question-answering pairs, with a vision-based locomotion policy.
    \item Uni-NaVid \cite{zhang2024uni}: A SOTA embodied agent that achieves superior performance across multiple tasks, including VLN, object navigation, embodied question answering, and human following, by leveraging massive navigation and question-answer datasets.
    \item StreamVLN \cite{wei2026streamvln}: A high-performance VLN framework that models navigation as a multi-turn dialogue. By incorporating an efficient KV cache management mechanism, it enables effective long-range history management.
    \item JanusVLN \cite{zeng2026janusvln}: This method introduces a dual-stream architecture that decouples spatial-geometric and visual-semantic memory. JanusVLN achieves efficient memory management and robust spatial understanding, resulting in state-of-the-art success rates on standard navigation benchmarks.
    \item DualVLN \cite{wei2026ground}: A dual-system navigation method that grounds intermediate visual goals with a VLM and executes them using a low-level action expert.
\end{itemize}
For each baseline, we adopt their official code, weights, and recommended hyperparameters to ensure a fair and reproducible assessment. This evaluation aims to highlight the performance gap between existing navigation paradigms and the demands of real-world request grounding, thereby establishing a clear baseline for the effectiveness of our proposed HiNav framework.

\subsection{HiNav Fine-tuning and Hyperparameters}
\noindent\textbf{Training Configurations.} For the Request Reasoner, we fine-tune the Qwen3-VL-8B \cite{bai2025qwen3vl} using LoRA targeting $\{q, v, o, k, gate, up, down\}$ projections with a rank of 8 via the LLaMA-Factory \cite{zheng2024llamafactory}. The batch size is set to 64, with a learning rate of $3.0 \times 10^{-5}$ using a cosine annealing schedule for one epoch. As for the Executor, it is initialized with Uni-NaVid \cite{zhang2024uni} weights, and the vision encoder remains frozen. We fine-tune for 3 epochs with a batch size of 256 and an initial learning rate of $5.0 \times 10^{-6}$ under a cosine decay. Both models are trained on a cluster of 8 NVIDIA A100 GPUs.

\noindent\textbf{Training Data Construction.} The fine-tuning dataset is derived exclusively from R2R-CE training trajectories \cite{krantz2020beyond}. Existing VLN data do not provide the temporally aligned subtask descriptions required by HiNav, so we synthesize hierarchical supervision from image-action trajectories. Directly asking a VLM to segment a full trajectory into complete subtasks is unstable; therefore, inspired by subtask-centric robotic data pipelines \cite{ma2026cyclevla}, we first perform coarse segmentation over the action sequence by aggregating consecutive identical low-level actions into action chunks. These chunks are often fragmented because navigation trajectories contain short corrective turns and noisy local adjustments. We then use Qwen3-VL-235B-A22B \cite{bai2025qwen3vl} to merge and refine action chunks according to image semantics, landmark changes, and the original route instruction, producing complete subtask spans and concise subtask descriptions. To ensure that the model learns reliable termination, the final subtask of each episode is constrained to be a Stop subtask. We further apply rule-based checks to detect frame-index overlaps, gaps, and temporal reversals, followed by VLM-based semantic verification for instruction-trajectory consistency. The resulting training set contains 9,927 episodes and approximately 420K image-action pairs. Training scenes are disjoint from all RG-VLN evaluation scenes, and no intermediate annotations from evaluation episodes are used.

To rigorously evaluate the generalization capability of HiNav across both navigation tasks and linguistic variations, we deliberately restrict the fine-tuning process to only the first request type, intentionally excluding the other two more diverse request variations. This experimental design allows us to assess whether HiNav can effectively interpret and follow unseen, complex, or diverse requests despite being trained on a constrained request set.

\noindent\textbf{Inference Setup.} During inference, the Request Reasoner updates subtasks every 4 steps, while the Executor performs action generation every 2 steps, following the configuration in \cite{zhang2024uni}. The step size for forward movement is set to $0.25\text{m}$, and the rotation angle is set to $30^\circ$.
To ensure trajectory coverage and prevent out-of-memory errors, we set the minimum and maximum keyframe limits to $N_\mathrm{min}=8$ and $N_\mathrm{max}=36$, respectively. The Request Reasoner is deployed using the vLLM serving framework \cite{kwon2023efficient} to optimize inference throughput and resource utilization.

\phantomsection\label{subsec:real_world_details}
\noindent\textbf{Real-World Deployment.} 
For our real-world experiments, we deploy HiNav on a Unitree Go2 quadruped robot paired with an RTX 4090 server. The robot is equipped with an Intel RealSense D435 RGB camera for image acquisition and an NVIDIA Jetson Orin module for robot-side communication and locomotion control. We follow the workflow \cite{wei2026streamvln}: the robot streams live visual data to the server via a high-speed WiFi connection, while the server executes the Request Reasoner and Executor to generate subtasks and actions, which are then transmitted back to the robot for execution. The Request Reasoner and Executor have average inference latencies of 478 ms and 192 ms, respectively, while the overall system averages 457 ms per navigation step. We observe occasional motion pauses due to the serial coupling between reasoning and execution. These interruptions are relatively minor and do not noticeably disrupt the overall navigation process. We acknowledge this limitation and will explore asynchronous reasoning to improve navigation smoothness in future work.

\PaperForICLR{\input{tables/sp_performance_diverse_r2r}}

\PaperFloatBarrier
\section{Benchmark Statistical Analysis}
\label{sec:sp_benchmark_stats}

The benchmark comprises the MP3D-Val-VLM, HM3D-Test-VLM, and HM3D-Test-Human splits described in the main text. To quantify linguistic diversity and task complexity, we analyze request-detail density, subtask structure, and lexical coverage, following the order of Figure~\ref{fig:sp_benchmark_analysis}.
\PaperForArxiv{\input{figures/benchmark_statistics}}

\noindent\textbf{Request-Detail Density.} For this distribution analysis, we use word-count-based request-detail density for a request $I$ and reference trajectory $\tau$, defined as $D(I,\tau)=|I|/L(\tau)$, where $|I|$ is the number of words in the request and $L(\tau)$ is the geodesic length of the reference trajectory. This metric measures how much linguistic guidance is provided per unit navigation distance, and we use it to evaluate whether the information density of RG-VLN requests is reasonable. As shown in Figure~\ref{fig:sp_benchmark_analysis}(a), the density distribution is concentrated in a moderate range rather than collapsing to either extremely sparse or overly verbose requests. This indicates that most requests provide sufficient target and spatial cues for grounding, while still avoiding step-by-step route specification. The distribution therefore supports the intended benchmark design: RG-VLN should reduce explicit navigation information without making the request unrealistically ambiguous or excessively detailed.

\noindent\textbf{Subtask Structural Balance.} We analyze subtask transitions in Figure~\ref{fig:sp_benchmark_analysis}(b). The generated requests cover diverse subtask structures, reflecting variation in landmark progression, turning behavior, and stopping conditions across episodes. This structural diversity complements the density analysis by showing that the benchmark contains varied navigation layouts while maintaining a controlled amount of language information per path distance.

\noindent\textbf{Linguistic Diversity and Intent Coverage.} As illustrated in Figure~\ref{fig:sp_benchmark_analysis}(c), the keyword distribution spans both navigation primitives and landmark-based spatial references, while goal-oriented verbs such as \textit{find} and \textit{wait} indicate that the requests are intent-driven rather than purely route-following. This lexical pattern is consistent with the RG-VLN construction goal: requests should expose target intent and spatial cues, but should not collapse back into dense, action-by-action VLN route instructions.

\PaperForICLR{\input{tables/sp_VLM_performance}}
\PaperForICLR{\input{tables/sp_runtime}}

\PaperFloatBarrier
\section{Additional Experimental Results}
\label{sec:sp_results}

\subsection{Performance Analysis across Diverse Requests}
\PaperForArxiv{\input{tables/sp_performance_diverse_r2r}}
As previously described, our benchmark leverages a multi-stage VLM prompting strategy to generate three distinct types of template-free requests with varied linguistic styles. Request type 1 typically begins with a question and omits explicit motion primitives, instead relying on spatial-geometric descriptions to guide the agent (e.g., \textit{"Could you turn on the kitchen lights? The light switches are on the stone wall before the kitchen island with the sink, and the island is in the kitchen which is ahead past the curio cabinet."}). Request types 2 and 3 still preserve the high-level intent of RG-VLN requests, while incorporating additional action cues that provide different levels of navigation specification (e.g., \textit{"Head into the kitchen past the big display cabinet and find the light switches on the stone pillar right before the island with the sink, I need to brighten up the space for dinner prep."} and \textit{"Go past the curio cabinet and into the kitchen, then stop at the light switch on the stone wall next to the main counter, I want to check the food I left in the oven."}).

To rigorously evaluate the generalization and robustness of the baselines and our HiNav, we present a detailed performance breakdown in Table~\ref{tab:sp_perf_div}, which reports results on the fixed R2R-CE-derived evaluation set of 4,793 episodes. Several key observations can be made.
First, across all three request types, HiNav maintains a clear lead, achieving the highest SR in every category. This consistently superior performance underlines the effectiveness of our framework in tackling the complexities of request-grounded VLN.
Second, all methods exhibit a performance dip on request type 1 compared to the other two types. This suggests that request type 1, which prioritizes spatial reasoning over explicit motion cues, presents a higher cognitive challenge for existing agents. Conversely, the additional action cues in request types 2 and 3 facilitate easier goal alignment, resulting in higher SRs across the board. 
Most notably, the Avg. Diff. metric reveals that HiNav exhibits the highest stability across diverse requests, with an average deviation of only 0.77\%, lower than all baselines. It is crucial to emphasize that HiNav is fine-tuned exclusively on request type 1. The fact that it generalizes so effectively to unseen request styles (2 and 3) stems from its hierarchical decomposition. By decoupling complex navigation into high-level request reasoning and low-level action execution, HiNav alleviates the reasoning bottleneck, enabling deeper semantic understanding and more robust execution in request-grounded scenarios.

\subsection{Performance Comparison of VLM-based Reasoning}
\PaperForArxiv{\input{tables/sp_VLM_performance}}

Table~\ref{tab:sp_vlm_performance} presents the performance of various open-source VLMs on the fixed R2R-CE-derived evaluation set of 4,793 episodes when integrated as high-level reasoners within the HiNav framework, including InternVL3.5-8B \cite{wang2025internvl355}, Qwen2.5-VL-7B \cite{bai2025qwen25vl}, Qwen3-VL-8B \cite{bai2025qwen3vl}, and Qwen3-VL30B-A3B \cite{bai2025qwen3vl}.
Experimental results show that off-the-shelf VLMs exhibit lower SRs than our method. Meanwhile, all VLM-based reasoners yield significantly higher OSR and STEP counts, indicating that these models primarily struggle with subtask termination uncertainty, leading to excessive and redundant trajectories. Among the open-source candidates, Qwen3-VL-8B delivers the best performance, consistent with its superior results on embodied benchmarks such as EmbSpatial-Bench \cite{du2024embspatial} and ERQA \cite{geminiroboticsgeminiroboticsteam2025gemini}. Ultimately, our method, which benefits from precise subtask supervision, achieves superior performance and outperforms Qwen3-VL-8B by 15.1 percentage points in SR.

\subsection{Quantitative Evaluation of Runtime Efficiency}
\PaperForArxiv{\input{tables/sp_runtime}}
We evaluate the runtime efficiency of HiNav against StreamVLN \cite{wei2026streamvln} on the fixed R2R-CE-derived evaluation set of 4,793 episodes using a single NVIDIA A100 GPU.
As summarized in Table~\ref{tab:sp_runtime}, HiNav outperforms StreamVLN by 4.0 percentage points in SR while achieving a marginally shorter mission duration (by a mere 0.05s). HiNav reaches the goal with fewer steps than StreamVLN, implying that its per-step operational latency is slightly higher due to the introduction of the high-level Request Reasoner.
These results demonstrate that our hierarchical architecture effectively balances overall efficiency and navigation performance. By decoupling subtask reasoning from action generation, HiNav leverages the temporal coordination between the slow Request Reasoner and the fast Executor. This design allows the agent to avoid redundant steps through more deliberate decision-making, without sacrificing real-time operational requirements in request-grounded scenarios.

\subsection{Reasoner-Executor Coordination}

\begingroup
\setlength{\intextsep}{6pt}
\input{tables/sp_planner_executor_coordination}
Table~\ref{tab:sp_planner_executor_coordination} studies the temporal coordination between the slow Request Reasoner and the fast Executor on the fixed R2R-CE-derived evaluation set of 4,793 episodes by varying the reasoner invocation interval. A very small interval, such as 2 steps, allows frequent re-reasoning but can make the system overly reactive to short-term observations; it also increases high-level reasoning overhead and yields a lower SR than the 4-step setting. In contrast, larger intervals reduce reasoner calls but delay subtask refreshes. When the interval grows to 8 or 12 steps, OSR remains competitive because the agent can still pass near the target, but SR and SPL decrease and STEP increases, indicating weaker stopping precision and more redundant execution. Invoking the Request Reasoner every 4 steps achieves the best SR and SPL while keeping the number of steps close to the minimum. We therefore use this setting as the default, matching the intended slow-fast design: the Reasoner provides stable short-horizon semantic guidance, while the Executor handles local action generation at a higher frequency.
\par\endgroup

\BeginPaperSingleTable{htbp}
\begin{minipage}[t]{0.48\textwidth}\vspace{0pt}
\input{tables/r2r_instruction_degradation}
\end{minipage}\hfill
\begin{minipage}[t]{0.48\textwidth}\vspace{0pt}
\input{tables/request_source_generalization}
\end{minipage}
\end{table}
\input{tables/density_length_analysis}

\PaperForICLR{\input{figures/navigation_examples}}

\PaperForArxiv{\clearpage}
\PaperForArxiv{\input{figures/navigation_examples}}
\subsection{Visualizations of Navigation Process}
Figure~\ref{fig:sp_visul} shows HiNav's trajectories in three request-grounding scenarios. The Request Reasoner decomposes underspecified requests (blue) into subtasks (green), which the Executor translates into atomic actions (red). The rightmost panels show failed JanusVLN \cite{zeng2026janusvln} trajectories, illustrating the benefit of connecting high-level request reasoning with low-level execution.

\PaperFloatBarrier
\section{VLM Prompts}
\label{sec:sp_prompt}
In this section, we provide the detailed prompts used in our RG-VLN benchmark construction and in the synthesis of training data. These prompts are designed to exploit the reasoning and multimodal understanding abilities of Qwen3-VL-235B-A22B \cite{bai2025qwen3vl}. We also present the prompt configurations used by the Request Reasoner and Executor during inference.

\subsection{Benchmark Construction}
To ensure the high-quality generation of free-form, diverse, and goal-oriented requests, we design prompts for each stage of the construction pipeline. The specific prompts for subtask analysis, request generation, quality verification, and self-correction are illustrated below.

\begin{quote}
\footnotesize
\noindent\textbf{Subtask Analysis}\\
\noindent\rule{\linewidth}{0.3pt}\\
\textbf{Role:} You are a Research Expert in Robot Vision-Language Navigation. You have just been provided with a sequence of robot navigation images (above) and an original route instruction.\\

\textbf{Task:} Decompose the entire navigation path shown in the images into a sequence of Atomic Subtasks based on the Global Route Instruction.\\

\textbf{Input:}\\
\hspace{2em}1. Global Route Instruction: "\textless instruction\textgreater"\\
\hspace{2em}2. Image Sequence: Provided above. Each image has a Red Step ID marked at the top-left; you MUST use these IDs to ground your temporal reasoning.\\

\textbf{Reasoning Process:}\\
Before generating the final JSON, you must analyze the image stream by following these steps:\\
\hspace{2em}1. Scan for Boundaries: Look at the Red Step IDs. Identify ranges of frames where the robot performs a consistent action.\\
\hspace{2em}2. Landmark Alignment: Check if the landmarks visible in these frame ranges match the original route instruction.\\
\hspace{2em}3. Merge Noise: If you see a very short segment of "Turning" in the middle of a "Straight" path, ignore it as sensor noise.\\

\textbf{Rules for Subtasks:}\\
\hspace{2em}1. Action Types: The "action" description implies one of three types:\\
\hspace{4em}- Straight: (e.g., "Go straight past the sofa")\\
\hspace{4em}- Turn: (e.g., "Turn left towards the bedroom")\\
\hspace{4em}- Stop: (e.g., "Stop in front of the bed")\\
\hspace{2em}2. Format: The "action" string must use the format: "[Verb] [Preposition] [Landmark]".\\
\hspace{4em}- Good: "Go straight down the hallway"\\
\hspace{4em}- Bad: "Move forward", "Turn", "See a door"\\
\hspace{2em}3. Merge Approach and Stop. If the robot is moving towards the final goal and then immediately stops at that goal within a few frames, merge these into a single "Stop" action.\\
\hspace{4em}- Bad: Step 4: "Go straight to the sofa", Step 5: "Stop at the sofa".\\
\hspace{4em}- Good: Step 4: "Stop in front of the sofa".\\
\hspace{2em}4. Mandatory Final Action: "Stop"\\
\hspace{4em}- Since the image sequence records the full path, the final subtask MUST describe the arrival at the destination using the "Stop" action.\\
\hspace{4em}- Even if the robot is still slightly moving towards the goal in the last few frames, interpret this as the final arrival.\\
\hspace{4em}- Example: Change "Go straight to the sofa" (at the end of video) -\textgreater{} "Stop in front of the sofa".\\

\textbf{Output Format:}\\
Output ONLY a JSON object containing a single key "subtasks", where each subtask includes a "step" number and an "action" description.\\
\noindent\rule{\linewidth}{0.3pt}
\end{quote}

\begin{quote}
\footnotesize
\noindent\textbf{Request Generation}\\
\noindent\rule{\linewidth}{0.3pt}\\
\textbf{Role:} You are a professional in Vision-Language Navigation (VLN) and human-computer interaction, expert at generating human-like underspecified navigation requests for robots to execute. You will be provided with decomposed atomic subtasks of a robot's navigation path and the corresponding navigation image sequence. Your core task is to generate a natural request that mimics human daily direction-giving: focus on "where the destination is" instead of "how to move there", retain all key spatial relationships, and avoid any specific movement descriptions.\\

\textbf{Input:}\\
\hspace{2em}1. A list of subtasks: \textless subtasks\textgreater\\
\hspace{2em}2. Image sequence (the step ID is marked in red text at the top-left corner of each image): \textless img\_list\textgreater\\

\textbf{Core Request Generation Rules:}\\
\hspace{2em}1. Key Spatial Relationship Retention: Reserve all critical spatial correlations between landmarks and the final destination from subtasks and images.\\
\hspace{2em}2. No Specific Movement Descriptions: Strictly avoid mentioning any robot locomotion actions (e.g., move forward/turn left/step, straight/turn/stop, backtracking) or movement-related adverbs.\\
\hspace{2em}3. Human-like Direction Logic: Fully follow how humans naturally give directions in daily life, using colloquial spatial description words.\\

\textbf{Two Mandatory Step-by-Step Tasks:}\\
Task 1: Infer a Realistic Navigation Purpose (Expressed as a Question)\\
\hspace{2em}- Infer a scenario-matching, realistic purpose based on the final destination (from subtasks) and landmark context (e.g., hallway, bathroom, sofa).\\
\hspace{2em}- The purpose must align with daily life logic and cover one of three dimensions (match the destination's typical usage):\\
\hspace{4em}1. Daily chores (e.g., clean the rug, tidy the coffee table).\\
\hspace{4em}2. Item-related needs (e.g., fetch a jacket, get a plate).\\
\hspace{4em}3. Interaction requirements (e.g., wait for me, come to me).\\
\hspace{2em}- If no specific items are in the subtasks, select an item from the image of the final destination (the item must be clearly visible in the final destination image and fit the daily usage of the destination).\\
\hspace{2em}- Ensure the destination implied by the purpose is consistent with the final destination in subtasks; express the purpose as a natural short question (no complex clauses).\\

Task 2: Describe the Final Destination's Spatial Position (Expressed as a Statement)\\
\hspace{2em}- Describe the precise spatial orientation and landmark correlation of the final destination only based on image visual information and subtask spatial relationships.\\
\hspace{2em}- Reference critical landmarks in the path and their relative positions to the destination.\\
\hspace{2em}- Use human-like spatial prepositions and description words; avoid robot/technical terms and any image/frame/step ID references.\\

\textbf{Output Format:}\\
Output only two parts in sequence, with no separation by line breaks or commas: a question for the navigation purpose (Task 1) followed by a statement for the spatial position of the final destination (Task 2).\\
\noindent\rule{\linewidth}{0.3pt}
\end{quote}

\begin{quote}
\footnotesize
\noindent\textbf{Check Generated Requests}\\
\noindent\rule{\linewidth}{0.3pt}\\
\textbf{Role:} You are a Vision Language Navigation (VLN) expert. Your task is to evaluate the generated request against the original route instruction and score it.\\

\textbf{Scoring Criteria:}\\
\hspace{2em}1. The goal must be relevant to the original destination and scenario-matching. The implied destination in the generated request must match the original route instruction's destination.\\
\hspace{2em}2. The spatial logic in the generated request must be fully consistent with the original route instruction (all key landmarks retained, correct spatial relationships). Correcting obvious typos in the original route instruction does NOT count as a violation.\\
\hspace{2em}3. The generated request should focus on the spatial relationships from the third-person view, avoiding specific movement verbs.\\

\textbf{Scoring Scale:}\\
\hspace{2em}- 1.0: No errors.\\
\hspace{2em}- 0.0: Any core error.\\

\textbf{Output JSON only:} \{"score": your request score, "reason": a brief reason (less than 100 words)\}.\\

\textbf{Input:}\\
\hspace{2em}- Original Route Instruction: \textless original\textgreater\\
\hspace{2em}- Generated Request: \textless request\textgreater\\
\hspace{2em}- Image sequences: \textless img\_list\textgreater\\
\noindent\rule{\linewidth}{0.3pt}
\end{quote}

\begin{quote}
\footnotesize
\noindent\textbf{Self-Correct Generated Requests}\\
\noindent\rule{\linewidth}{0.3pt}\\
\textbf{Role:} You are a VLN (Vision-Language Navigation) request reviser. Your task is to revise the provided generated request based on the given evaluation JSON and the original route instruction.\\

\textbf{Inputs:}\\
\hspace{2em}- Original route instruction: \textless instruction\textgreater\\
\hspace{2em}- Generated request: \textless request\textgreater\\
\hspace{2em}- Evaluation JSON: \textless evaluation\_json\textgreater{} // schema: \{ "score": 1.0|0.0, "reason": "..." \}\\

\textbf{Repair policy:}\\
\hspace{2em}- If score is 1.0: Return the generated request unchanged.\\
\hspace{2em}- If score is 0.0: Fix only what is needed to solve the violation based on the original route instruction. Do not add objects/locations/actions not present in the instruction. Preserve the original path logic. Prefer minimal edits.\\
\hspace{2em}- If ambiguity arises, choose the least assumptive phrasing that remains faithful to the original route instruction (e.g., keep original nouns; avoid inventing adjectives or counts).\\
\hspace{2em}- Keep wording close to the generated request; avoid paraphrasing unless needed for compliance.\\
\hspace{2em}- Address typos (spelling, grammar, or punctuation errors) as part of violation fixes: Apply minimal edits to correct obvious typos (e.g., "dinning" -> "dining", "coutch" -> "couch", "on the to the right" -> "on the right") without altering the original intent or spatial references. Follow the principle of minimal edit distance to avoid unnecessary changes.\\

\textbf{Procedure:}\\
\hspace{2em}1. Read the original route instruction and infer the path logic.\\
\hspace{2em}2. Revise the generated request to resolve violations.\\
\hspace{2em}3. Output only the corrected request.\\

Only output the corrected request (no extra explanations, labels, or formats).\\
\noindent\rule{\linewidth}{0.3pt}
\end{quote}

\subsection{Fine-Tuning Dataset Synthesis}
For the synthesis of our fine-tuning dataset, we employ Qwen3-VL-235B-A22B \cite{bai2025qwen3vl} to facilitate the refinement and validation of subtask chunks. The corresponding prompt for chunk refinement is provided below.

\begin{quote}
\footnotesize
\noindent\textbf{Refine Subtask Chunks}\\
\noindent\rule{\linewidth}{0.3pt}\\
\textbf{Role:} You are an expert Robot Navigation Video Analyst. Your goal is to Group raw physical actions into high-level semantic subtasks.\\

\textbf{Inputs:}\\
\hspace{2em}- A Global Instruction (the high-level goal).\\
\hspace{2em}- A list of Raw Chunks (based on action).\\
\hspace{4em}- Each Chunk has an ID (e.g., 0, 1, 2...).\\
\hspace{4em}- Each Chunk covers a specific time range.\\
\hspace{4em}- The Chunk IDs are NOT frame IDs. A chunk can contain many frames.\\

\textbf{Global Instruction Analysis:}\\
First, understand the user's intent. Identify key landmarks (e.g., "plant", "door", "kitchen") and spatial relations (e.g., "past", "towards", "through").\\

\textbf{Processing Rules (Apply strictly):}\\
\hspace{2em}1. Intelligent Merging\\
\hspace{4em}- Scenario: A sequence of actions where the agent is primarily moving towards a goal, but includes short physical actions (e.g., 1-2 frames of "Turn Right" or "Turn Left") at the start, middle, or end of the sequence.\\
\hspace{4em}- "Stop" chunk cannot be merged with any other chunk.\\
\hspace{2em}2. Rules for Subtasks:\\
\hspace{4em}- Action Types: The "action" description implies one of three types: Straight (e.g., "Go straight past the sofa"), Turn (e.g., "Turn left towards the bedroom"), and Stop (e.g., "Stop in front of the bed").\\
\hspace{4em}- Format: The "action" string must use the format: "[Verb] [Preposition] [Landmark]".\\
\hspace{4em}- Subtasks should be concise and correct, only depicting the intent reflected by the chunks and ignoring minor adjustments (typically under 2 frames).\\
\hspace{2em}3. Matching Rules:\\
\hspace{4em}- Each subtask must contain at least one chunk.\\
\hspace{4em}- Each chunk can only belong to one subtask.\\

\textbf{Your Tasks:}\\
\hspace{2em}1. Landmark Analysis\\
\hspace{4em}- Analyze the image frames associated with each chunk.\\
\hspace{4em}- Identify the visible landmarks and their spatial roles.\\
\hspace{4em}- Track landmark state changes across chunks (e.g., appearing, disappearing).\\
\hspace{4em}- Ignore the physical action labels in this step.\\
\hspace{2em}2. Hard Boundary Identification (Landmark-Driven)\\
\hspace{4em}- Identify hard boundaries between adjacent chunks.\\
\hspace{4em}- Chunks separated by a hard boundary MUST NOT belong to the same subtask.\\
\hspace{2em}3. Semantic Chunk Grouping\\
\hspace{4em}- Decide whether adjacent chunks should be merged or kept separate based on semantic intent.\\
\hspace{4em}- Suppress noise chunks that only support alignment or continuation.\\
\hspace{4em}- Treat a "Turn" chunk as semantic ONLY if it causes a landmark change.\\
\hspace{2em}4. Subtask Formation and Description\\
\hspace{4em}- Each final group of chunks becomes one subtask.\\
\hspace{4em}- Describe each subtask in a concise manner.\\

\textbf{Output Format:}\\
Output a list of subtasks and list the "chunk\_ids" that belong to each subtask in the JSON format.\\
\noindent\rule{\linewidth}{0.3pt}
\end{quote}

\subsection{Inference Prompts}
After fine-tuning, our framework requires only streamlined prompts during inference. For the Request Reasoner, the prompt consists of the global navigation request and sequential visual contexts. For the Executor, which is fine-tuned upon Uni-NaVid \cite{zhang2024uni}, we maintain its original prompt structure but augment it with the generated subtasks as additional guidance.

\begin{quote}
\footnotesize
\noindent\textbf{High-Level Request Reasoner}\\
\noindent\rule{\linewidth}{0.3pt}\\
You are an expert Vision-Language Navigation reasoner. Your task is to determine the NEXT high-level semantic subtask, based on the navigation request, the visual observation history and the current visual observation. A subtask is an abstract, goal-oriented action.\\

Navigation Request:\\
\textless request\textgreater\\
Visual Observation History:\\
\textless history\_img\textgreater\\
Current Visual Observation:\\
\textless current\_img\textgreater\\

Output the subtask:\\
\noindent\rule{\linewidth}{0.3pt}
\end{quote}

\begin{quote}
\footnotesize
\noindent\textbf{Low-Level Executor}\\
\noindent\rule{\linewidth}{0.3pt}\\
Imagine you are a robot programmed for navigation tasks. You have been given a video of historical observations and an image of the current observation \textless image\textgreater. Your assigned request is: "\textless request\textgreater". The current subtask you need to execute is: "\textless subtask\textgreater". Analyze this series of images to determine your next four actions. The predicted action should be one of the following: forward, left, right, or stop.\\
\noindent\rule{\linewidth}{0.3pt}
\end{quote}
\PaperForICLR{\input{figures/human_interfaces}}

\PaperForArxiv{\clearpage}
\PaperForArxiv{\input{figures/human_interfaces}}
\section{Human Evaluation and Annotation Interfaces}
\label{sec:sp_human_interfaces}

To support human-written request collection and human validity assessment, we build web interfaces for request annotation and human evaluation, as shown in Figure~\ref{fig:sp_human_interfaces}. The request annotation interface in Figure~\ref{fig:sp_human_annotation_website} presents the navigation observation sequence and asks annotators to write a natural request that implies the target endpoint through intent and spatial cues. The human evaluation interface in Figure~\ref{fig:sp_human_eval_website} presents human-written and VLM-generated requests in an anonymized form, where volunteers rate linguistic diversity, goal abstraction, naturalness, and task validity, and additionally judge whether the request is human-written.

\PaperForArxiv{\clearpage}
\section{Limitations and Future Work}
\label{sec:sp_conclusion}
\noindent\textbf{Limitations.} Despite the promising results achieved by HiNav, several limitations remain. First, our current RG-VLN benchmark is confined to static indoor environments. However, intelligent agents should ideally demonstrate robust navigation capabilities across both indoor and outdoor dynamic settings. Second, the requests in our benchmark are fixed and do not account for human-in-the-loop adjustments. In real-world scenarios, human intent is often volatile, requiring agents to handle interruptions and dynamic re-planning. Finally, HiNav is constrained to discrete action outputs, and the serial coupling between the Request Reasoner and Executor can lead to motion stuttering, limiting the framework's adaptability in dynamic environments.

\noindent\textbf{Future Work.}
As a foundational step toward request-grounded embodied navigation, we outline several promising directions for future research:
\begin{itemize}
    \item \textbf{Hybrid Indoor-Outdoor Navigation:} We plan to extend our benchmark to encompass seamless transitions between indoor and outdoor environments and introduce complex dynamic entities, such as pedestrians and vehicles~\cite{zhong2025cooptrack}, evaluating proactive social-spatial interaction capabilities \cite{peng2026freeaskworld}.
    \item \textbf{Dynamic Instruction Following:} To further challenge the agent's intelligence, we intend to introduce dynamic command updates during navigation, evaluating the agent's capacity for real-time task re-planning \cite{shi2025hi}.
    \item \textbf{Continuous Trajectory Planning:} We aim to integrate continuous trajectory planning techniques \cite{janner2022planning,zhou2025autovla} to enable smoother navigation and better adaptation to complex, dynamic environments.
    \item \textbf{Real-world Deployment:} We anticipate that our proposed RG-VLN task and framework will contribute significantly to the development of practical service robotics and intelligent mobility aids, such as robotic guide dogs.
\end{itemize}

%% file: figures/benchmark_statistics.tex
\BeginPaperFigure{t}
    \centering
    \begin{subfigure}[b]{0.34\textwidth}
        \centering
        \includegraphics[width=\textwidth]{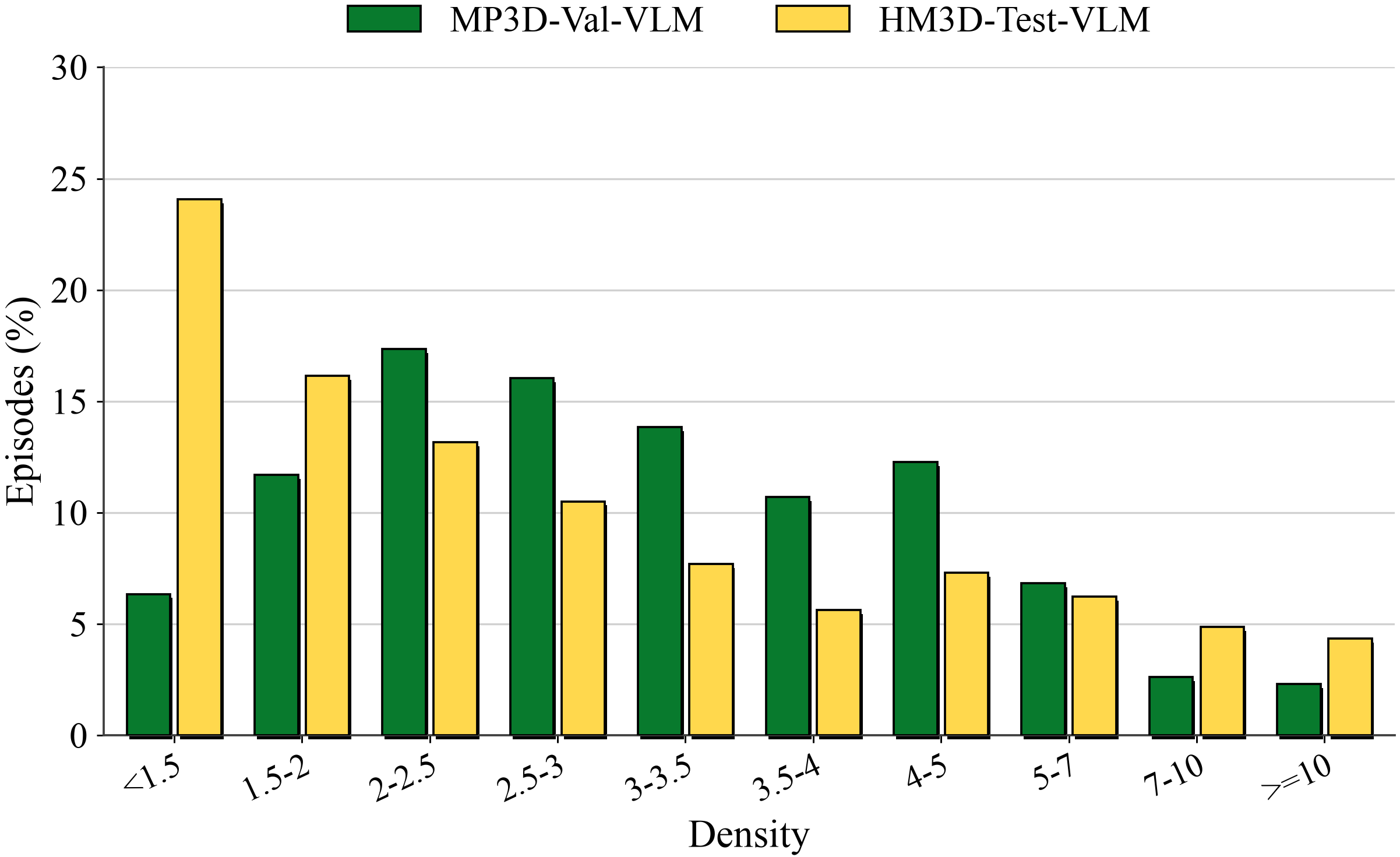}
        \caption{Request-detail density}
        \label{fig:sp_bench_ana_sub3}
    \end{subfigure}
    \begin{subfigure}[b]{0.32\textwidth}
        \centering
        \includegraphics[width=\textwidth]{figures/freecompress-subtask_sankey.pdf}
        \caption{Subtask structure}
        \label{fig:sp_bench_ana_sub4}
    \end{subfigure}
    \begin{subfigure}[b]{0.32\textwidth}
        \centering
        \includegraphics[width=\textwidth]{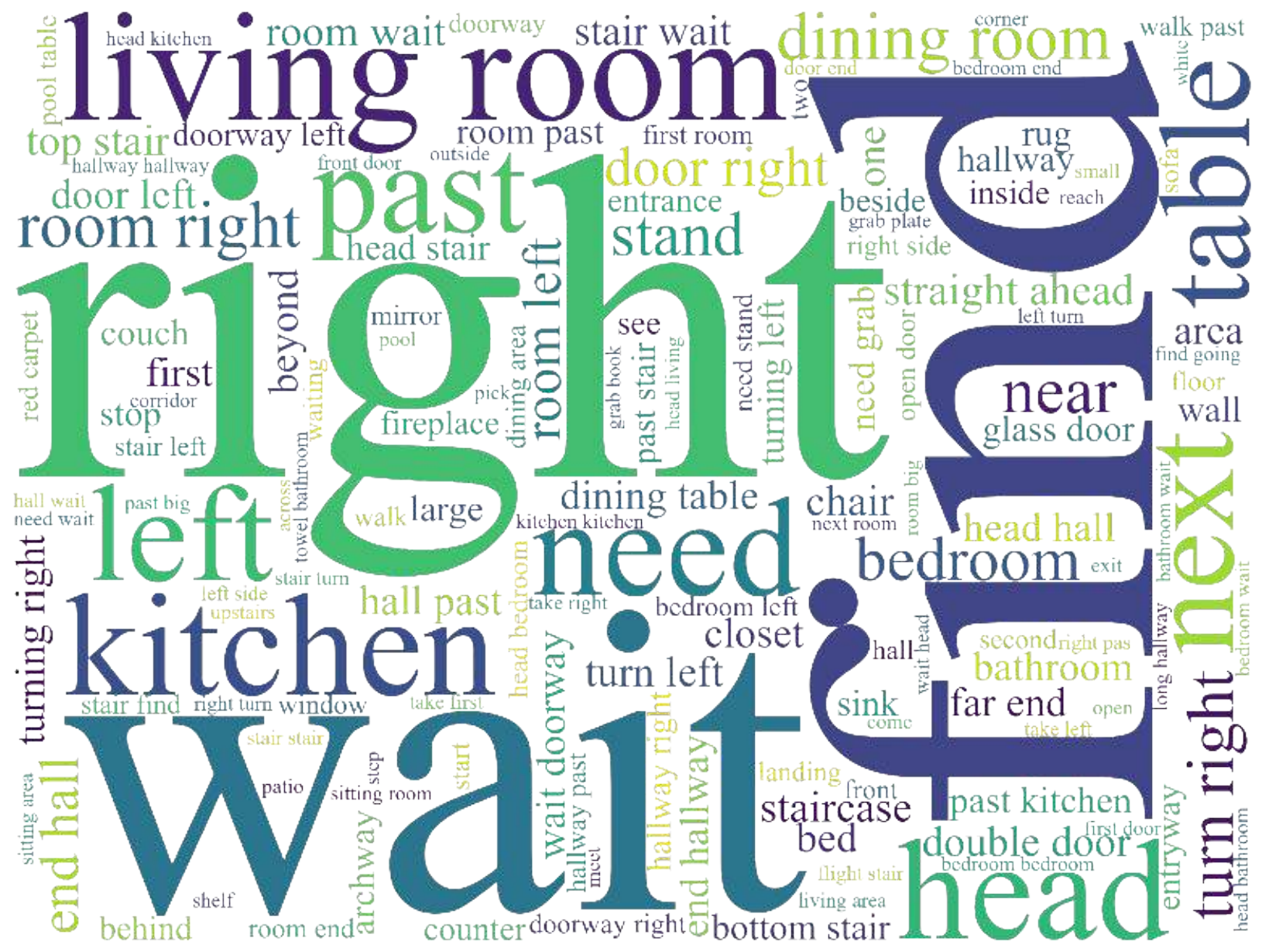}
        \caption{Keyword distribution}
        \label{fig:sp_bench_ana_sub1}
    \end{subfigure}
    \caption{Statistical analysis of the RG-VLN benchmark. Subfigures show (a) request-detail density, (b) subtask transition structure, and (c) request keyword distribution.}
    \label{fig:sp_benchmark_analysis}
\end{figure*}

%% file: tables/sp_performance_diverse_r2r.tex
\BeginPaperTable{t!}
\caption{Performance analysis across diverse requests on the fixed R2R-CE-derived evaluation set of 4,793 episodes. Metrics include Success Rate (SR), Success weighted by Path Length (SPL), Oracle Success Rate (OSR), Navigation Error (NE), and Steps Taken (STEP). For SR, values in parentheses denote the deviation from the model's Overall SR. Avg. Diff. represents the mean of the absolute deviations, which serves as a metric to evaluate the robustness of different methods across varied request types. Bold values indicate the best performance in each row.
    }
    \label{tab:sp_perf_div}
    \centering
    \resizebox{\linewidth}{!}{
    \PaperAppendixTableFont
    \setlength{\tabcolsep}{2pt}
    \begin{tabular}{l|c|cccccc} 

    \toprule
     \textbf{Req.} & \textbf{Metrics} & \textbf{NaVid}\cite{zhang2024navid} & \textbf{Uni-NaVid}\cite{zhang2024uni} & \textbf{StreamVLN}\cite{wei2026streamvln}  & \textbf{NaVILA}\cite{cheng2024navila} & \textbf{JanusVLN}\cite{zeng2026janusvln} & \textbf{HiNav (Ours)}\\
     \midrule 

    \multirow{5}{*}{\textbf{1}} & \textbf{SR(\%)$\uparrow$} & 21.4(-2.9) & 26.6(-4.1) & 29.9(-2.5) & 22.5(-4.2) & 19.2(-10.9) & 35.3(-1.1) \\
    & \textbf{SPL(\%)$\uparrow$} & 17.7 & 23.8 & 26.7 & 21.0& 16.6 & 28.3\\
    & \textbf{OSR(\%)$\uparrow$} & 29.2 & 34.5 & 37.9 & 28.2 & 32.3 & 42.9 \\
    & \textbf{NE(m)$\downarrow$} & 7.73 & 7.81 & 7.39 & 7.72 & 8.03 & 7.57 \\
    & \textbf{STEP$\downarrow$} & 77.0 & 60.5 & 83.6 & 98.3 & 113.7 & 69.7\\ 
    \midrule 

    \multirow{5}{*}{\textbf{2}} & \textbf{SR(\%)$\uparrow$} & 24.7(+0.4) & 32.7(+2.0)& 33.7(+1.3) & 27.7(+1.0)& 35.2(+5.1)& 36.5(+0.1) \\
    & \textbf{SPL(\%)$\uparrow$} & 20.4 & 28.8 & 29.6 & 24.9 & 32.0 & 29.7 \\
    & \textbf{OSR(\%)$\uparrow$} & 34.0 & 41.4 & 43.3 & 36.8 & 44.6 & 42.7 \\
    & \textbf{NE(m)$\downarrow$} & 7.27 & 7.23 & 7.14 & 7.54 & 6.90 & 7.38 \\
    & \textbf{STEP$\downarrow$} & 80.8 & 65.8 & 87.4 & 121.6 & 106.5 & 65.8\\ 
    \midrule 

    \multirow{5}{*}{\textbf{3}} & \textbf{SR(\%)$\uparrow$} & 26.9(+2.6) & 33.2(+2.5) & 33.8(+1.4) & 30.3(+3.6) & 36.7(+6.6) & 37.5(+1.1) \\
    & \textbf{SPL(\%)$\uparrow$} & 22.8 & 29.1 & 29.7 & 26.9 & 33.1 & 30.5  \\
    & \textbf{OSR(\%)$\uparrow$} & 35.7 & 42.2 & 44.9 & 40.9 & 47.8 & 45.1 \\
    & \textbf{NE(m)$\downarrow$} & 7.14 & 7.15 & 7.10 & 7.23 & 6.84 & 7.53 \\
    & \textbf{STEP$\downarrow$} & 77.5 & 66.1 & 93.1 & 118.7 & 106.3 & 67.2\\
    \midrule 
    \multicolumn{2}{c|}{\textbf{Overall SR(\%)$\uparrow$}} & 24.3 & 30.7 & 32.4 & 26.7 & 30.1 & \textbf{36.4} \\
    \midrule

    \multicolumn{2}{c|}{\textbf{Avg. Diff.(\%)$\downarrow$}} & 1.97 & 2.87 & 1.73 & 2.93 & 7.53 & \textbf{0.77} \\

    \bottomrule
    \end{tabular}
    }

    \PaperForICLR{\vspace{-1.0em}}
\end{table*}

%% file: tables/sp_VLM_performance.tex
\BeginPaperTable{t!}
\caption{Navigation performance of various VLM-based reasoners on the fixed R2R-CE-derived evaluation set of 4,793 episodes. Best and second-best results are shown in \textbf{bold} and \underline{underlined}, respectively.
        }
        \label{tab:sp_vlm_performance}
    \centering
        \PaperAppendixTableFont
        \setlength{\tabcolsep}{4pt}
        \begin{tabular}{l|ccccc} 

        \toprule
        \textbf{Method} & \textbf{SR (\%)$\uparrow$} & \textbf{SPL (\%)$\uparrow$} & \textbf{OSR (\%)$\uparrow$} & \textbf{NE (m)$\downarrow$}  & \textbf{STEP$\downarrow$} \\
        \midrule

        \textbf{InternVL3.5-8B} \cite{wang2025internvl355} & 15.3 & 8.4 & 49.2 & 10.13 & 145.6\\ 
        \textbf{Qwen2.5-VL-7B} \cite{bai2025qwen25vl} & 14.1 & 7.8 & \underline{49.5} & 10.58 & 150.9\\
        \textbf{Qwen3-VL-30B-A3B} \cite{bai2025qwen3vl} & 17.5 & 9.9 & \textbf{50.4} & 9.80 & 138.1\\
        \midrule
        \textbf{Qwen3-VL-8B} \cite{bai2025qwen3vl} & \underline{21.3} & \underline{13.7} & 47.7 & \underline{9.40} & \underline{120.2}\\

        \textbf{HiNav (Ours)} & \textbf{36.4} & \textbf{29.5} & 43.5 & \textbf{7.49} & \textbf{67.6}  \\
        \bottomrule
        \end{tabular}

\end{table*}

%% file: tables/sp_runtime.tex
\BeginPaperTable{t!}
\caption{Comparison of task completion time and navigation performance on the fixed R2R-CE-derived evaluation set of 4,793 episodes. Avg. Time denotes the average time to complete a single evaluation episode. Best and second-best results are shown in \textbf{bold} and \underline{underlined}, respectively.
    }
    \label{tab:sp_runtime}
    \centering
    \PaperAppendixTableFont
    \setlength{\tabcolsep}{5pt}
    \begin{tabular}{l|ccccc} 

    \toprule
    \textbf{Method} & \textbf{SR (\%)$\uparrow$} & \textbf{SPL (\%)$\uparrow$} & \textbf{OSR (\%)$\uparrow$} & \textbf{STEP $\downarrow$} & \textbf{Avg. Time (s)$\downarrow$} \\
    \midrule

    \textbf{StreamVLN} \cite{wei2026streamvln} & \underline{32.4} & \underline{28.6} & \underline{41.9} & \underline{87.9} & \underline{15.05}\\

    \textbf{HiNav (Ours)} & \textbf{36.4} & \textbf{29.5} & \textbf{43.5} & \textbf{67.6} & \textbf{15.00} \\

    \bottomrule
    \end{tabular}

\end{table*}

%% file: tables/sp_planner_executor_coordination.tex
\BeginPaperCoordinationTable
\captionsetup{position=top,skip=2pt}
\caption{Reasoner-executor coordination on the fixed R2R-CE-derived evaluation set of 4,793 episodes. Frequency denotes the interval of reasoner invocation, measured in navigation steps. Best and second-best results are shown in \textbf{bold} and \underline{underlined}, respectively.}
    \label{tab:sp_planner_executor_coordination}
    \centering
    \PaperTableFont
    \setlength{\tabcolsep}{2pt}
    \begin{tabular*}{\PaperCoordinationTableWidth}{@{\extracolsep{\fill}}ccccc@{}}
        \toprule
        \textbf{Freq.} & \textbf{SR}$\uparrow$ & \textbf{SPL}$\uparrow$ & \textbf{OSR}$\uparrow$ & \textbf{STEP}$\downarrow$ \\
        \midrule
        2 & 33.6 & \underline{27.7} & 41.3 & \textbf{65.6} \\
        \textbf{4} & \textbf{36.4} & \textbf{29.5} & 43.5 & \underline{67.6} \\
        8 & \underline{34.2} & 27.5 & \underline{44.0} & 71.8 \\
        12 & 33.6 & 26.6 & \textbf{45.0} & 75.2 \\
        \bottomrule
    \end{tabular*}

\EndPaperCoordinationTable

%% file: tables/r2r_instruction_degradation.tex
\begingroup
    \centering
    \caption{Impact of request--action fine-tuning on pretrained instruction-following capabilities. Both models are evaluated using the original R2R instructions corresponding to our evaluation trajectories. SR, SPL, and OSR are reported in percentage points, and NE in meters.}
    \label{tab:r2r_instruction_degradation}
    \resizebox{\linewidth}{!}{\begin{tabular}{lcccc}
        \toprule
        Model & SR$\uparrow$ & SPL$\uparrow$ & OSR$\uparrow$ & NE$\downarrow$ \\
        \midrule
        Frozen Uni-NaVid & \textbf{52.1} & \textbf{48.1} & \textbf{57.0} & \textbf{5.08} \\
        Vanilla fine-tuning & 47.7 & 43.2 & 51.8 & 6.54 \\
        \bottomrule
    \end{tabular}}
\endgroup

%% file: tables/request_source_generalization.tex
\begingroup
    \centering
    \caption{HiNav performance across request sources on the same trajectories. Differences and 95\% confidence intervals are in percentage points.}
    \label{tab:request_source_generalization}
    \PaperTableFont
    \resizebox{\linewidth}{!}{\begin{tabular}{llcc}
        \toprule
        Model & Comparison & $\Delta$SR & 95\% CI \\
        \midrule
        HiNav & Human $-$ Qwen & +1.7 & [$-9.70$, $+13.26$] \\
        HiNav & Qwen $-$ InternVL & +1.6 & [$-5.67$, $+8.73$] \\
        \bottomrule
    \end{tabular}}
\endgroup

%% file: tables/density_length_analysis.tex
\subsection{Path-Length Controls for Word-Count-Based Density}
\label{subsec:density_length_control}
We additionally analyze the original word-count-based request-detail density, $D(I,\tau)=|I|/L(\tau)$, where $|I|$ is the number of words in request $I$ and $L(\tau)$ is the geodesic path length of reference trajectory $\tau$. We partition MP3D-Val-VLM episodes into three equal-sized density groups. Table~\ref{tab:word_count_density} shows that SR decreases by 15.9--25.5 percentage points from the high-density to the low-density group across all seven methods. This indicates a consistent association between less linguistic navigation guidance per unit distance and lower navigation success.
\input{tables/word_count_density}
\par
However, word count is a crude proxy for semantic navigation information: a long request may be vague, whereas a short request may contain informative landmarks and spatial relations. Dividing by geodesic path length also introduces a dependency on path length, potentially confounding request specification with path difficulty. Table~\ref{tab:density_path_lengths} confirms that lower-density episodes tend to have longer paths. RG-VLN request length increases by approximately 6.4 words per 10 m, compared with 70.8 words per 10 m for detailed VLN-CE instructions, a reduction of approximately 91\% in the growth rate. Unlike detailed route instructions, RG-VLN requests primarily describe navigation intent, key landmarks, and spatial relations without specifying complete routes.

\par
To control for path length, we stratify episodes into 2 m path-length bins, divide each bin into three density groups, and calculate weighted SRs using identical bin weights across all groups and models. As shown in Table~\ref{tab:density_length_control}, all seven methods achieve higher SR in the high-density group than in the low-density group. Thus, the positive association between word-count-based request density and navigation performance persists after controlling for path-length distributions.
\BeginPaperSingleTable{htbp}
\begin{minipage}[t]{0.48\textwidth}\vspace{0pt}
\PaperTableFont

\centering
\caption{Geodesic path-length distributions across the original word-count-based density terciles. All lengths are in meters.}
\label{tab:density_path_lengths}
\begin{tabular}{lccc}
\toprule
Density & Mean & Median & P25--P75 \\
\midrule
Low & 16.58 & 14.74 & 10.86--21.27 \\
Medium & 10.58 & 9.89 & 8.32--12.00 \\
High & 7.65 & 7.62 & 5.92--9.15 \\
\bottomrule
\end{tabular}

\end{minipage}\hfill
\begin{minipage}[t]{0.48\textwidth}\vspace{0pt}
\PaperTableFont

\centering
\caption{Length-controlled evaluation of the original word-count-based density. Values are weighted SR (\%).}
\label{tab:density_length_control}
\begin{tabular}{lccc}
\toprule
Method & Low & Medium & High \\
\midrule
NaVid & 15.0 & 18.8 & 18.0 \\
Uni-NaVid & 27.2 & 29.4 & 33.2 \\
StreamVLN & 13.5 & 18.5 & 18.7 \\
NaVILA & 15.0 & 18.1 & 21.3 \\
JanusVLN & 21.6 & 23.6 & 24.7 \\
DualVLN & 26.3 & 30.7 & 27.7 \\
HiNav (Ours) & 35.3 & 42.3 & 46.1 \\
\bottomrule
\end{tabular}

\end{minipage}
\end{table}

%% file: tables/word_count_density.tex
\BeginPaperTable{t}
\caption{Performance across word-count-based request-detail densities on MP3D-Val-VLM. Lower density indicates less linguistic guidance per unit geodesic distance and is used as a proxy for available navigation information. SR, SPL, and OSR are reported in percentage points, and NE in meters. Within each group, the best results are \textbf{bold} and second-best \underline{underlined}.}
    \label{tab:word_count_density}
    \centering
    \PaperTableFont
    \setlength{\tabcolsep}{\PaperWideTableSpacing} 
    \begin{tabular}{lcccccccccccc}
        \toprule
        & \multicolumn{4}{c}{\textbf{High Density}}
        & \multicolumn{4}{c}{\textbf{Medium Density}}
        & \multicolumn{4}{c}{\textbf{Low Density}} \\
        \cmidrule(lr){2-5} \cmidrule(lr){6-9} \cmidrule(lr){10-13}
        \textbf{Method}
        & \textbf{SR}$\uparrow$ & \textbf{SPL}$\uparrow$ & \textbf{OSR}$\uparrow$ & \textbf{NE}$\downarrow$
        & \textbf{SR}$\uparrow$ & \textbf{SPL}$\uparrow$ & \textbf{OSR}$\uparrow$ & \textbf{NE}$\downarrow$
        & \textbf{SR}$\uparrow$ & \textbf{SPL}$\uparrow$ & \textbf{OSR}$\uparrow$ & \textbf{NE}$\downarrow$ \\
        \midrule
        NaVid \cite{zhang2024navid}
        & 30.9 & 24.0 & 46.5 & 6.02 & 21.7 & 18.5 & 31.4 & 7.77 & 13.9 & 11.9 & 19.1 & 11.9 \\
        Uni-NaVid \cite{zhang2024uni}
        & 50.0 & 41.2 & 62.8 & 5.33 & 42.1 & 37.1 & 49.9 & 6.84 & 27.8 & 24.3 & \underline{32.7} & 10.5 \\
        StreamVLN \cite{wei2026streamvln}
        & 34.0 & 28.4 & 52.0 & 6.40 & 30.6 & 27.2 & 40.9 & 7.47 & 18.1 & 16.5 & 24.0 & 11.8 \\
        NaVILA \cite{cheng2024navila}
        & 33.2 & 29.2 & 47.4 & 6.29 & 26.2 & 23.9 & 35.6 & 7.79 & 15.8 & 14.5 & 21.7 & 12.0 \\
        JanusVLN \cite{zeng2026janusvln}
        & 40.0 & 35.6 & 55.1 & 5.78 & 29.6 & 26.9 & 40.9 & 7.55 & 20.8 & 18.8 & 27.6 & 11.0 \\
        DualVLN \cite{wei2026ground}
        & \underline{52.9} & \textbf{45.6} & \underline{64.0} & \textbf{4.42}
        & \underline{46.0} & \underline{41.7} & \underline{52.1} & \textbf{5.74}
        & \underline{28.7} & \underline{26.0} & 31.6 & 10.0 \\
        \textbf{HiNav (Ours)}
        & \textbf{62.9} & \underline{45.1} & \textbf{69.5} & \underline{4.65}
        & \textbf{54.1} & \textbf{43.9} & \textbf{59.2} & \underline{6.16}
        & \textbf{37.4} & \textbf{31.4} & \textbf{40.4} & \textbf{9.97} \\
        \bottomrule
    \end{tabular}

\end{table*}

%% file: figures/navigation_examples.tex
\BeginPaperFigure{t!} 
    \centering
    \begin{subfigure}{\PaperNavigationExampleWidth} 
        \centering
        \includegraphics[width=\textwidth]{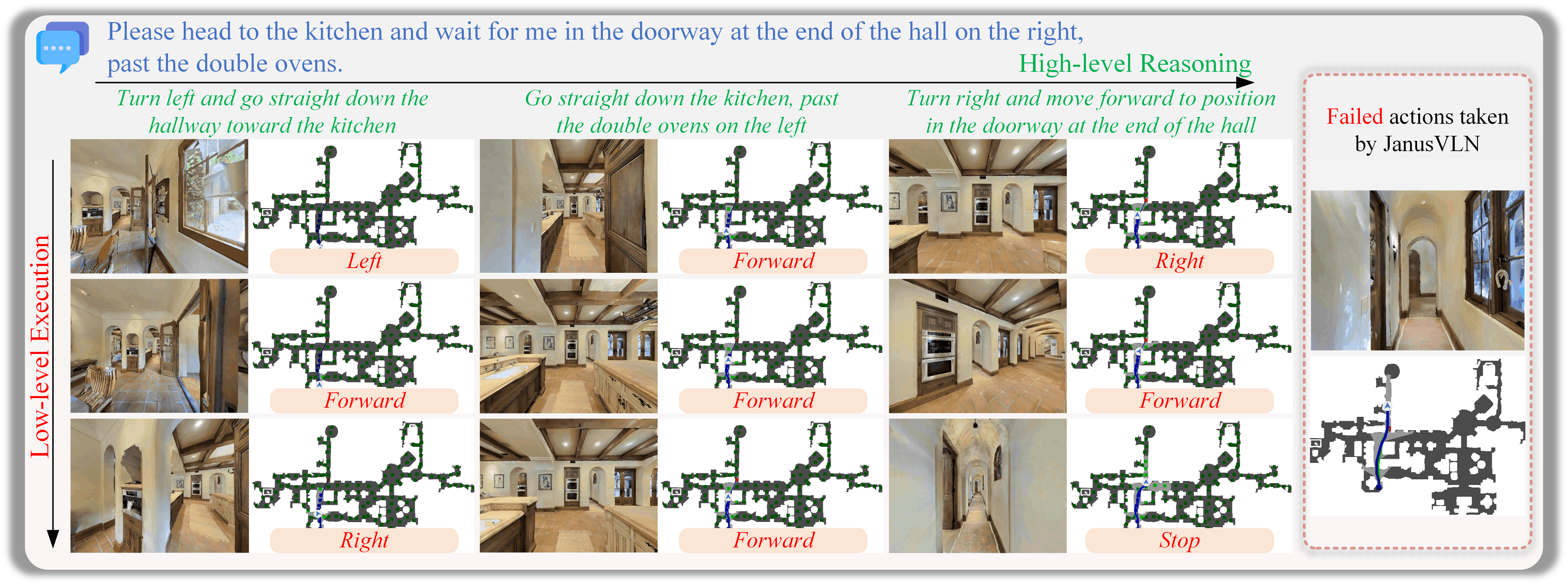}
        \caption{Evaluation Episode 1.}
        \label{fig:sp_demo1}
    \end{subfigure}
    \\[0.5ex] 
    \begin{subfigure}{\PaperNavigationExampleWidth}
        \centering
        \includegraphics[width=\textwidth]{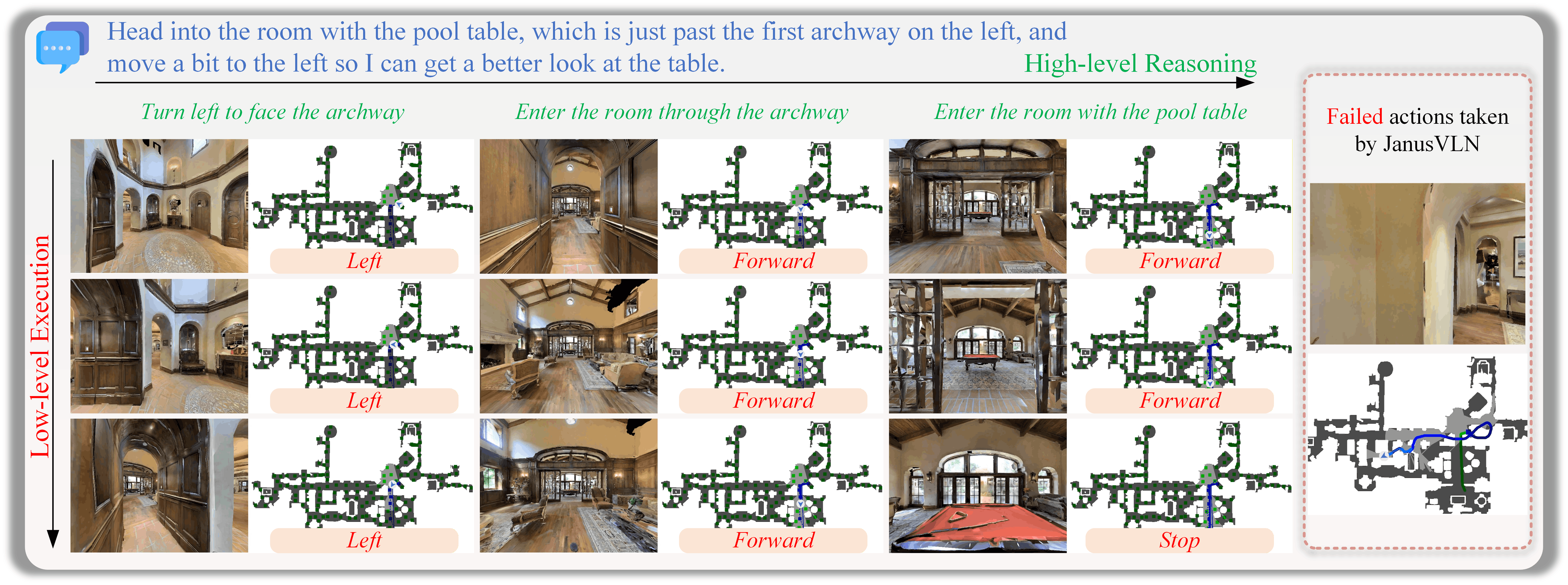}
        \caption{Evaluation Episode 2.}
        \label{fig:sp_demo2}
    \end{subfigure}
    \\[0.5ex]
    \begin{subfigure}{\PaperNavigationExampleWidth}
        \centering
        \includegraphics[width=\textwidth]{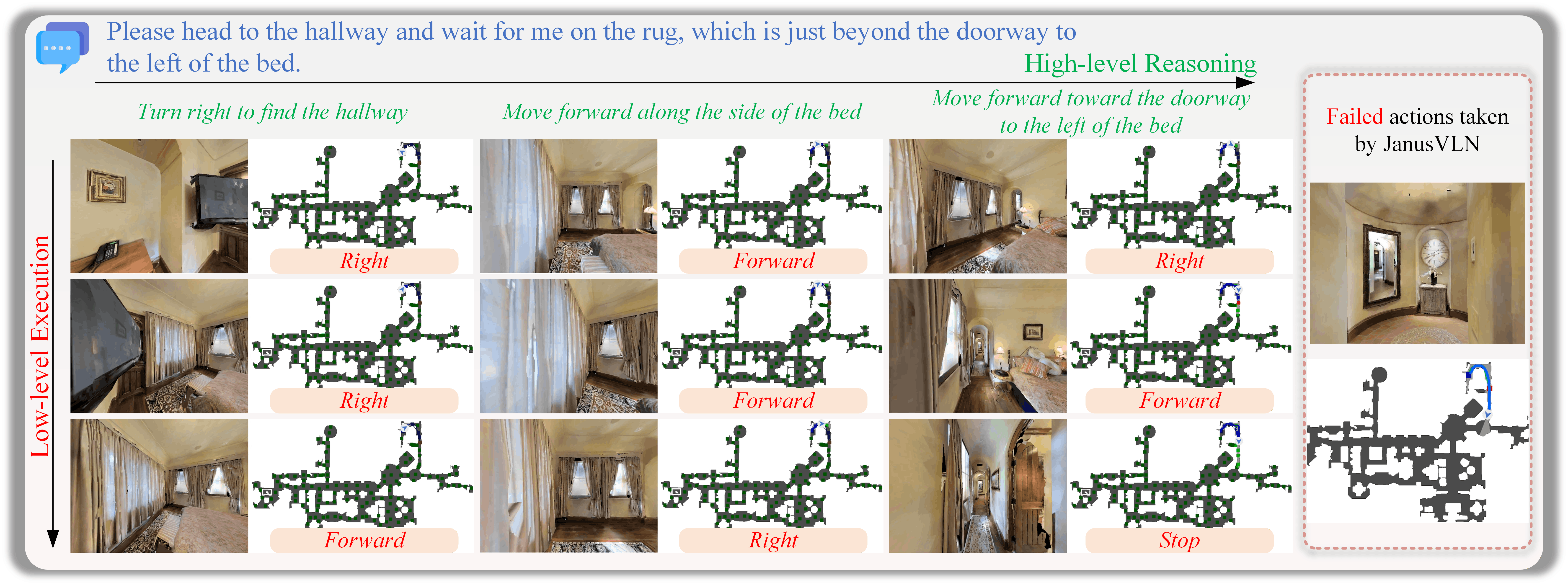}
        \caption{Evaluation Episode 3.}
        \label{fig:sp_demo3}
    \end{subfigure}

    \caption{Qualitative visualization of HiNav's navigation process. The input underspecified request is decomposed by the Request Reasoner into sequential subtasks, which are then translated by the Executor into actions. The rightmost panel displays failed trajectories from the baseline JanusVLN \cite{zeng2026janusvln} for comparison. Note that only keyframes and their corresponding subtasks are presented here for brevity. More complete navigation episodes are provided in RG-VLN.mp4.}
    \label{fig:sp_visul}
\end{figure*}

%% file: figures/human_interfaces.tex
\BeginPaperSingleFigure{!htbp}
    \centering
    \begin{subfigure}[t]{0.44\textwidth}
        \centering
        \includegraphics[width=\linewidth,height=\PaperInterfaceHeight,keepaspectratio]{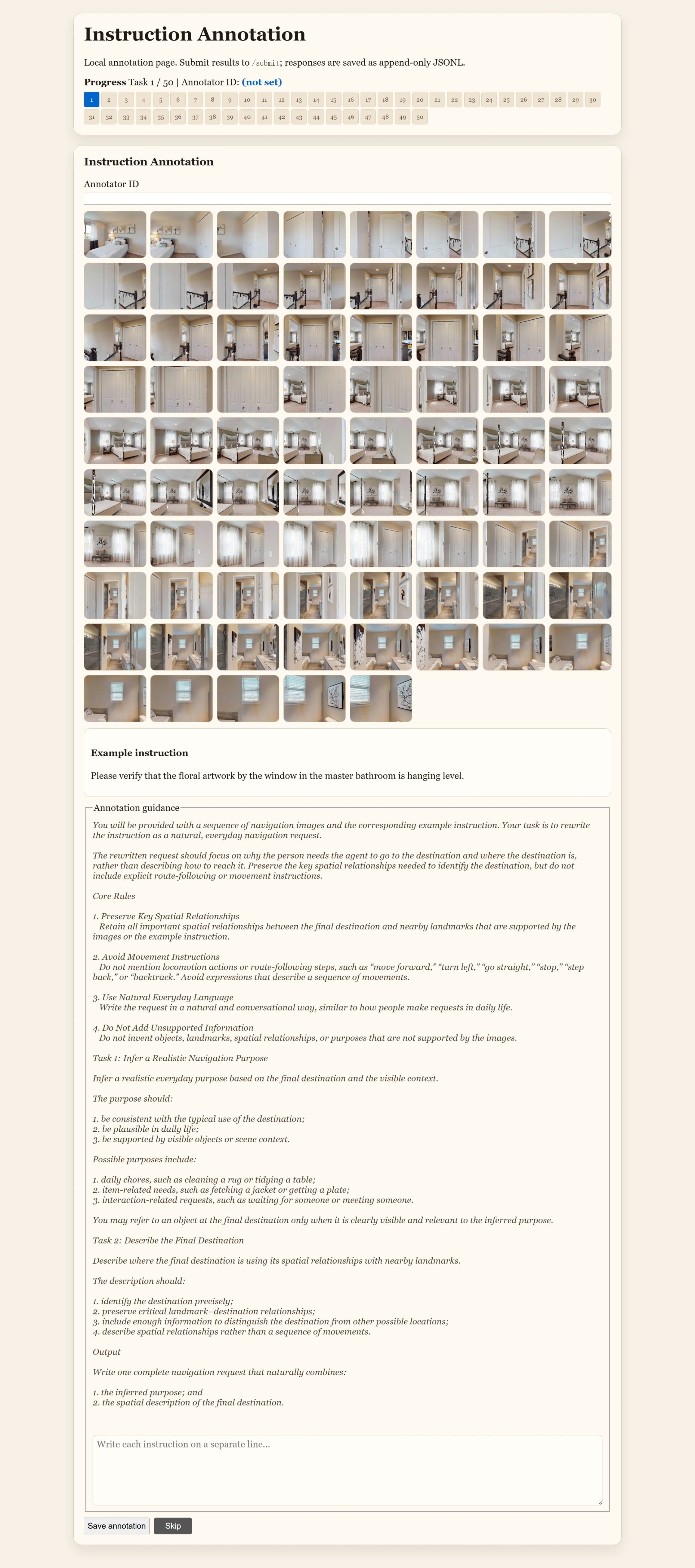}
        \caption{Request annotation interface.}
        \label{fig:sp_human_annotation_website}
    \end{subfigure}
    \hfill
    \begin{subfigure}[t]{0.44\textwidth}
        \centering
        \includegraphics[width=\linewidth,height=\PaperInterfaceHeight,keepaspectratio]{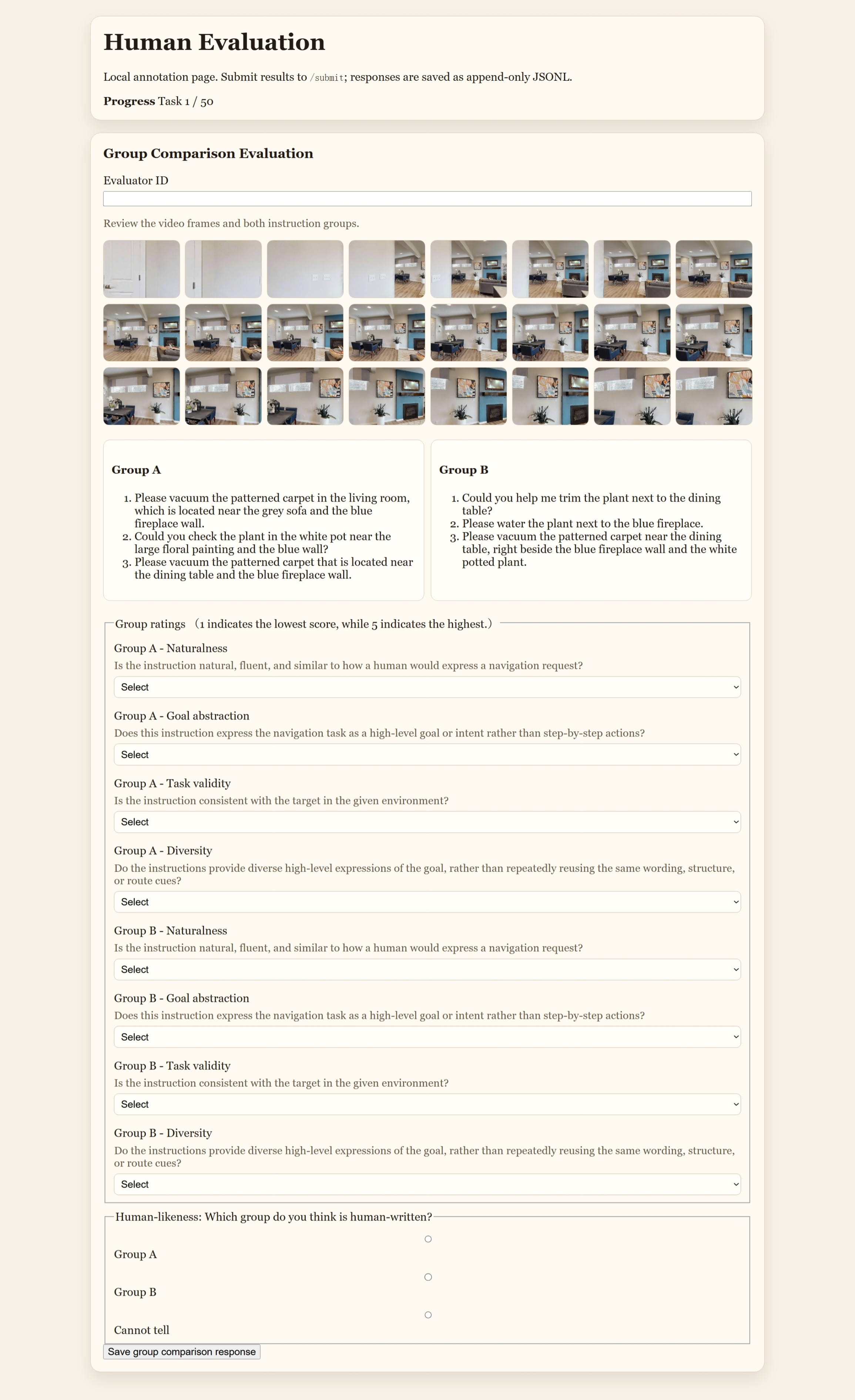}
        \caption{Human evaluation interface.}
        \label{fig:sp_human_eval_website}
    \end{subfigure}
    \caption{Human-facing interfaces used for RG-VLN request annotation and human evaluation. The annotation interface in (a) collects human-written requests from trajectory observations, while the evaluation interface in (b) collects blind judgments on request quality and human-likeness.}
    \label{fig:sp_human_interfaces}
\end{figure}